\documentclass[final,10pt,1p,authoryear]{elsarticle}

\usepackage{amsmath,amssymb,amsfonts,mathtools}
\allowdisplaybreaks

\usepackage{graphicx}
\usepackage{textcomp}
\usepackage{float}
\usepackage{booktabs}
\usepackage{array}
\usepackage{tabulary}
\usepackage{tabularx}
\usepackage{xltabular}
\usepackage{multirow}
\usepackage{makecell}
\usepackage{wrapfig}
\usepackage[figuresright]{rotating}
\usepackage{tablefootnote}
\usepackage{placeins}
\usepackage[caption=false,font=footnotesize]{subfig}

\usepackage{colortbl}
\usepackage{soul}
\usepackage{xcolor}
\definecolor{rone}{HTML}{0000FF}   
\definecolor{rtwo}{HTML}{FF0000}   
\newcommand{\Rone}[1]{{\color{rone}#1}}
\newcommand{\Rtwo}[1]{{\color{rtwo}#1}}
\renewcommand{\Rone}[1]{#1}
\renewcommand{\Rtwo}[1]{#1}

\usepackage[colorlinks=true,citecolor=black,linkcolor=black,urlcolor=black]{hyperref}
\usepackage{url}

\usepackage{tikz}
\usetikzlibrary{arrows.meta,positioning,fit,shapes.geometric,calc,svg.path}

\usepackage{algorithm}
\usepackage{algpseudocode}
\floatname{algorithm}{Formulation}
\newtheorem{hypothesis}{$ \mathcal H$}
\algnewcommand\algorithmicinput{{Input:}}
\algnewcommand\Input{\item[\algorithmicinput]}
\algnewcommand\algorithmicoutput{{Output:}}
\algnewcommand\Output{\item[\algorithmicoutput]}
\algnewcommand\algorithmicdfne{{Define:}}
\algnewcommand\dfne{\item[\algorithmicdfne]}
\algnewcommand\algorithmicinitialize{{Initialize:}}
\algnewcommand\Initialize{\item[\algorithmicinitialize]}
\algnewcommand\algorithmicproc{{Procedure}}
\algnewcommand\proc{\item[\algorithmicproc]}
\algnewcommand\algorithmiceproc{{End Procedure}}
\algnewcommand\eproc{\item[\algorithmiceproc]}
\algnewcommand\algorithmicbefd{\underline{Before Deployment:}}
\algnewcommand\befd{\item[\algorithmicbefd]}
\algnewcommand\algorithmicaftd{\underline{After Deployment:}}
\algnewcommand\aftd{\item[\algorithmicaftd]}

\usepackage{xparse}
\usepackage{xkeyval}
\usepackage{morewrites}
\usepackage{scalerel}
\usepackage{pgf} 
\usepackage{pifont}

\newcommand{\Fmod}{F_{\mathrm{modular}}}
\newcommand{\Fint}{F_{\mathrm{integrated}}}
\newcommand{\MAE}{\mathrm{MAE}}
\newcommand{\PICP}{\mathrm{PICP}}
\newcommand{\MPIW}{\mathrm{MPIW}_{80}}
\newcommand{\QS}{\mathrm{QS}}
\newcommand{\Dcov}{\Delta_{\mathrm{cov}}}

\definecolor{orcidlogocol}{HTML}{A6CE39}
\tikzset{orcidlogo/.pic={
\fill[orcidlogocol] svg{M256,128c0,70.7-57.3,128-128,128C57.3,256,0,198.7,0,128C0,57.3,57.3,0,128,0C198.7,0,256,57.3,256,128z};
\fill[white] svg{M86.3,186.2H70.9V79.1h15.4v48.4V186.2z}
             svg{M108.9,79.1h41.6c39.6,0,57,28.3,57,53.6c0,27.5-21.5,53.6-56.8,53.6h-41.8V79.1z M124.3,172.4h24.5c34.9,0,42.9-26.5,42.9-39.7c0-21.5-13.7-39.7-43.7-39.7h-23.7V172.4z}
             svg{M88.7,56.8c0,5.5-4.5,10.1-10.1,10.1c-5.6,0-10.1-4.6-10.1-10.1c0-5.6,4.5-10.1,10.1-10.1C84.2,46.7,88.7,51.3,88.7,56.8z};}}
\newcommand\orcidicon[1]{\href{https://orcid.org/#1}{\mbox{\scalerel*{%
\begin{tikzpicture}[yscale=-1,transform shape]\pic{orcidlogo};\end{tikzpicture}}{|}}}}

\newwrite\authorbibfile
\AtBeginDocument{\immediate\openout\authorbibfile=\jobname.aub}
\AtEndDocument{%
  \immediate\closeout\authorbibfile
  \InputIfFileExists{\jobname.aub}{}{}
}

\makeatletter
\define@key{authorbib}{scale}[1]{\def\AuthorbibKVMacroScale{#1}}
\define@key{authorbib}{wraplines}[10]{\def\AuthorbibKVMacroWraplines{#1}}
\define@key{authorbib}{imagewidth}[4cm]{\def\AuthorbibKVMacroImagewidth{#1}}
\define@key{authorbib}{overhang}[10pt]{\def\AuthorbibKVMacroOverhang{#1}}
\define@key{authorbib}{imagepos}[l]{\def\AuthorbibKVMacroImagepos{#1}}
\makeatother

\presetkeys{authorbib}{imagepos=l,imagewidth=4cm,wraplines=15,overhang=20pt}{}

\newlength{\AuthorbibTopSkip}
\newlength{\AuthorbibBottomSkip}
\NewDocumentCommand{\authorbibliography}{+o+m+m+m}{%
  \IfNoValueTF{#1}{}{%
    \setkeys{authorbib}{#1}%
    \immediate\write\authorbibfile{%
      \string\begin{wrapfigure}[\AuthorbibKVMacroWraplines]{\AuthorbibKVMacroImagepos}[\AuthorbibKVMacroOverhang]{\AuthorbibKVMacroImagewidth}^^J
      \string\includegraphics[scale=\AuthorbibKVMacroScale]{#2}^^J
      \string\end{wrapfigure}^^J
    }%
  }%
  \IfNoValueTF{#3}{%
    \typeout{Warning: No author name}%
  }{%
    \immediate\write\authorbibfile{%
      \unexpanded{\vspace{\AuthorbibTopSkip}}^^J
      \string\noindent\relax
      \unexpanded{{#3}\par}^^J
      \string\noindent\relax
      \unexpanded{#4}^^J
      \unexpanded{\vspace{\AuthorbibBottomSkip}}^^J
    }%
  }%
}



\makeatletter
\def\subsubsection{\@startsection{subsubsection}{3}{\z@}{0.5ex plus 0.1ex minus 0.1ex}{1ex plus 0.1ex}{\normalfont\normalsize\itshape}}
\def\BState{\State\hskip-\ALG@thistlm}
\makeatother

\begin{document}

\begin{frontmatter}

\title{Reliability-Aware Model-Dependent Uncertainty Placement under Data Asymmetry for Probabilistic Load Forecasting\tnoteref{label0}}

\author[itu]{Gulcihan Ozdemir}
\author[um]{Sarah Al-Shareeda\corref{cor1}}
\cortext[cor1]{Corresponding Author}
\tnotetext[label0]{This work was supported by the Research Fund of Istanbul Technical University under Project Number 47198. Authors' email addresses: ozdemirg@itu.edu.tr (Gulcihan Ozdemir) and salshareeda@um.edu.my (Sarah Al-Shareeda).}

\affiliation[itu]{{Informatics Institute, Istanbul Technical University, Istanbul, Turkey}}
\affiliation[um]{{Faculty of Computer Science and Information Technology, Universiti Malaya, Kuala Lumpur, Malaysia}}

\begin{abstract}
\Rone{Reliable probabilistic load forecasting supports safe day-ahead grid operation, yet forecasters trained on rich data often face degraded inputs at deployment. How this train-deployment mismatch affects uncertainty estimates is underexplored. We propose a unified framework that separates preprocessing, the predictive model, and the uncertainty operator, making the placement of uncertainty a controllable design variable. Any model can be paired with a modular placement, which appends residual quantiles to a deterministic forecast, or an integrated placement, which learns the quantiles inside the model. A paired protocol tests both placements on the same days with degraded and with complete inputs, separating placement effects from degradation effects. The framework thus addresses the mismatch by identifying, for each model, the placement whose intervals stay reliable when inputs degrade. Across seven forecasters from five families, the preferred placement depends on the architecture: the modular placement is more reliable for most models, whereas the integrated placement yields sharp but under-calibrated intervals or recovers coverage by widening them. The mismatch widens intervals in 71.4\% of the model-placement configurations and degrades reliability in 57.1\%, and the placement gap persists without it. For day-ahead operation, placement shifts scheduling mismatch by 18.2\% and reserve-band width by 84.3\% on average. Integrated SARIMAX almost halves the daily cost, from 5.94 to 3.14\,USD, only by shrinking the reserve band, which raises its coverage error from 0.258 to 0.717. Modular XGBoost gives the best cost-reliability balance: a coverage error of 0.154 at 1.67\,USD/day. Uncertainty placement is therefore a system-level design choice.}
\end{abstract}


\end{frontmatter}

\section{Introduction}\label{sec:intro}
Probabilistic load forecasting plays an important role in smart-grid energy management, where day-ahead scheduling and demand-response actions depend on reliable forecasts and accurate uncertainty bounds \Rtwo{\citep{en19030741}}. However, in practice, forecasting models are often developed under richer conditions than those available at deployment, creating a form of covariate shift in which the input distribution changes from training to inference. During training, we may have multivariate sensing and high temporal resolution, whereas real-time operation suffers from sensor failures, noisy or delayed measurements, lower sampling rates, communication constraints, and limited access to exogenous variables. As a result, both prediction accuracy and uncertainty quality may degrade in deployment \Rtwo{\citep{11314216,shimodaira2000covariate}}.

\begin{figure}[!htb]
\centering
\resizebox{\columnwidth}{!}{%
\begin{tikzpicture}[
  font=\normalsize,
  >=latex,
  cell/.style={
    draw, rounded corners=6pt,
    line width=0.7pt,
    align=center,
    inner xsep=11pt,
    inner ysep=9pt,
    text width=4.35cm,
    minimum height=3.75cm,
  },
  hdr/.style={
    draw, rounded corners=6pt,
    line width=0.7pt,
    align=center,
    inner xsep=10pt,
    inner ysep=8pt,
    text width=4.35cm,
    minimum height=1.45cm,
  },
  rowlbl/.style={
    draw, rounded corners=6pt,
    line width=0.7pt,
    align=center,
    inner xsep=9pt,
    inner ysep=8pt,
    text width=2.8cm,
    minimum height=3.75cm,
  },
]

\def\colX{6.11cm}
\def\rowY{4.75cm}

\node[hdr, fill=black, draw=black] (asymHdr) at (.6, 0)
  {\textbf{\textcolor{white}{Asymmetric ($X \neq X'$)}}\\
  \includegraphics[width=.61\columnwidth]{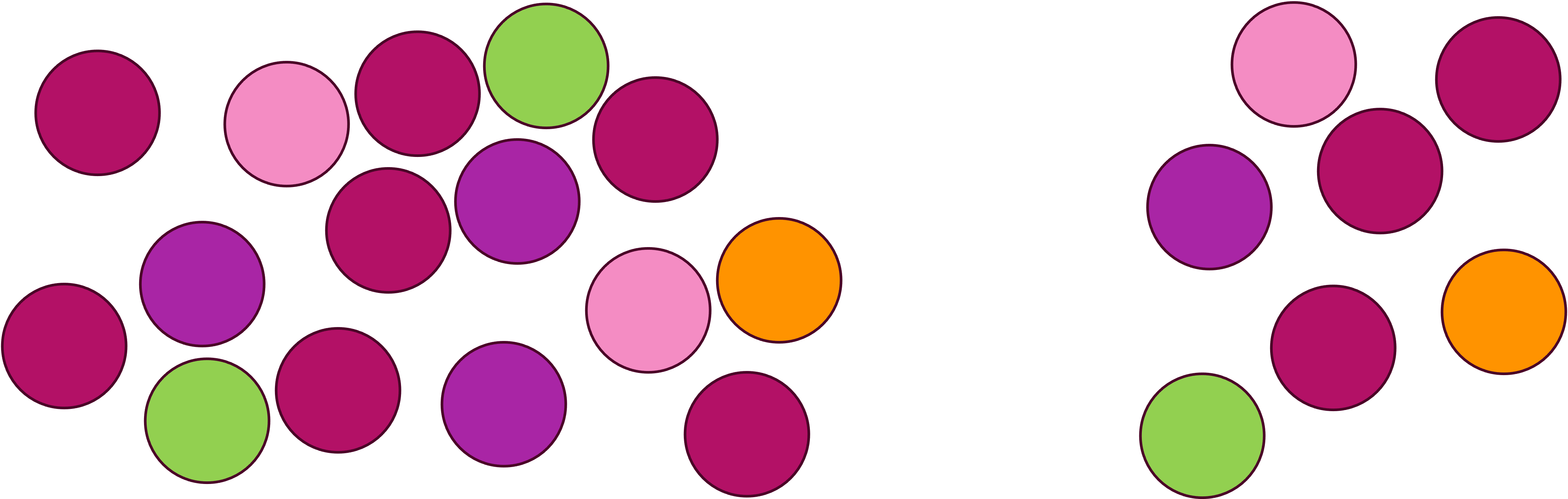}};

\node[hdr, fill=black, draw=black] (symHdr) at (\colX, 0)
  {\textbf{\textcolor{white}{Symmetric ($X = X'$)}}\\
  \includegraphics[width=.48\columnwidth]{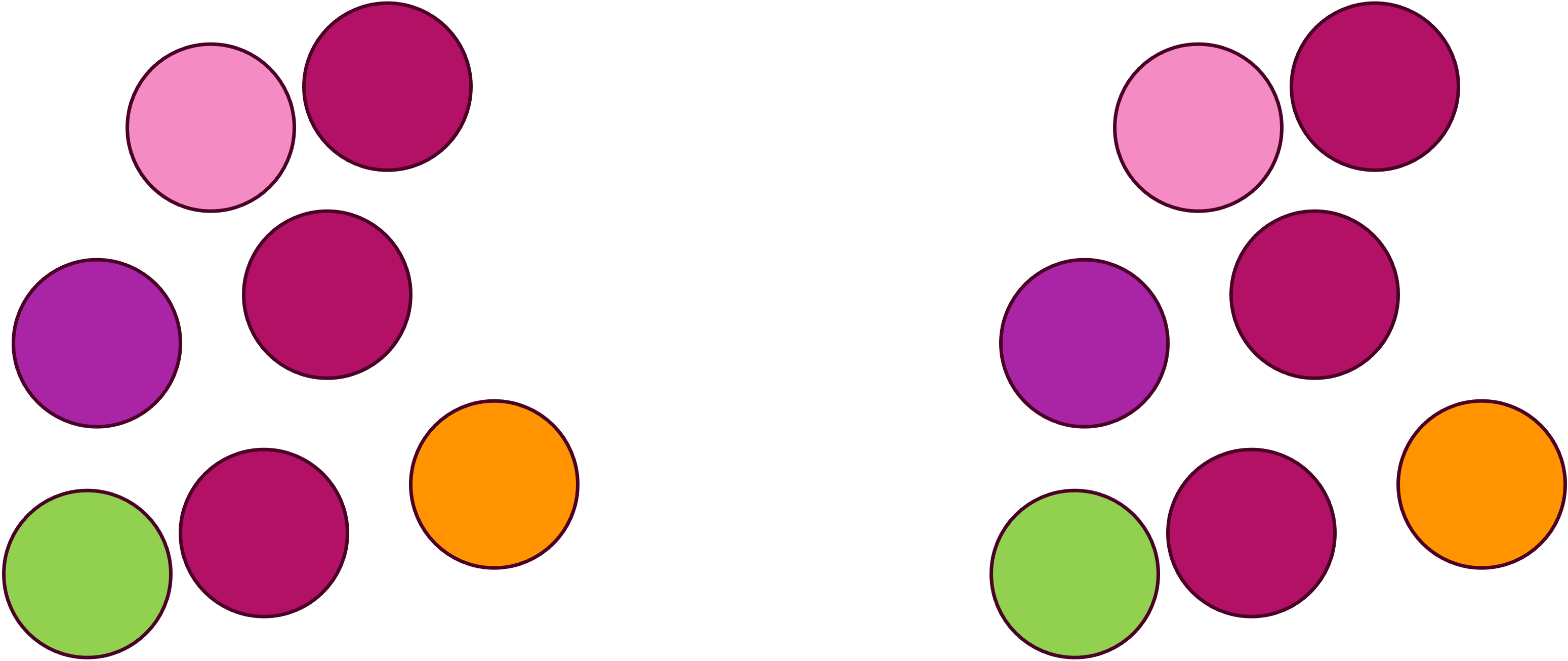}};

\draw[->, line width=0.6pt, color=black]
  ([xshift=-2.45cm,yshift=0.3cm]asymHdr.north west) --
  ([xshift=.2cm,yshift=0.3cm]symHdr.north east)
  node[midway, above=2pt, font=\normalsize, color=black]
  {decreasing deployment mismatch};

\node[rowlbl, fill=black, draw=black] (modLbl) at (-3.95cm, -3.5cm)
  {\textbf{\textcolor{white}{\underline {Modular}}}\\[3pt]
   {\textcolor{white}{Uncertainty $U$ added after prediction $M$}}};

\node[rowlbl, fill=black, draw=black] (intLbl) at (-3.95cm, -3.8cm-\rowY)
  {\textbf{\textcolor{white}{\underline{Integrated}}}\\[3pt]
   {\textcolor{white}{Uncertainty $U$ embedded inside the model $M$}}};

\draw[->, line width=0.6pt, color=black]
  ([xshift=-0.1cm,yshift=0.95cm]modLbl.north west) --
  ([xshift=-0.1cm,yshift=-0.35cm]intLbl.south west);

\node[rotate=90, font=\normalsize, color=black, anchor=south]
  at ([xshift=-0.1cm]$(modLbl.west)!0.5!(intLbl.west)$)
  {uncertainty placement};

\node[cell, fill=white, draw=black] (c12) at (.6, -3.5cm) {%
  {\small Uncertainty: coverage is recovered, but intervals widen.}\\
  \includegraphics[width=.61\columnwidth]{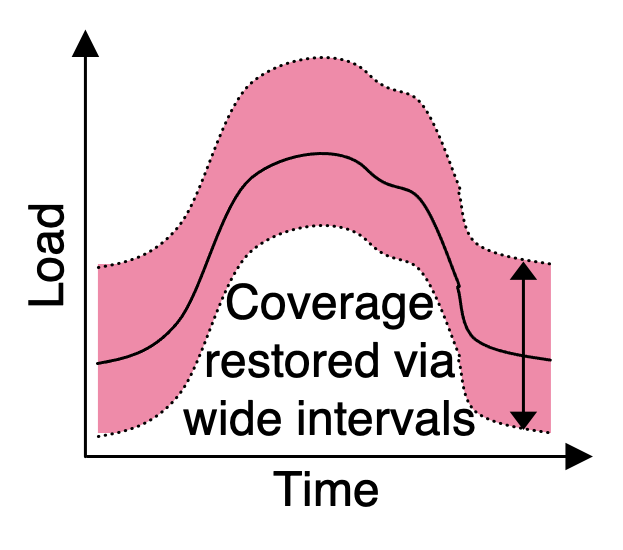}\\
  \textcolor{black}{\rule{3.75cm}{0.4pt}}\\
  {\small Grid effect: safer reserves, higher cost.}
};

\node[cell, fill=white, draw=black] (c11) at (\colX, -3.5cm) {%
  {\small Uncertainty: calibration stays stable with moderate width.}\\
  \includegraphics[width=.69\columnwidth]{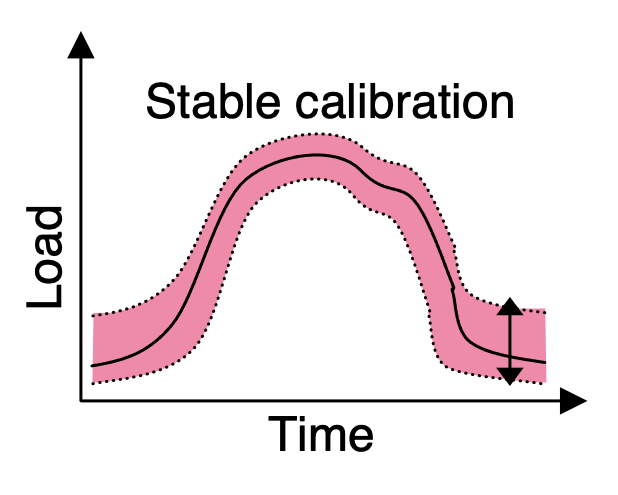}\\
  \textcolor{black}{\rule{3.75cm}{0.4pt}}\\
  {\small Grid effect: reliable reserves, fewer mismatches.}
};

\node[cell, fill=white, draw=black] (c22) at (.6, -3.8cm-\rowY) {%
  {\small Uncertainty: calibration degrades and width becomes uneven.}\\
  \includegraphics[width=.61\columnwidth]{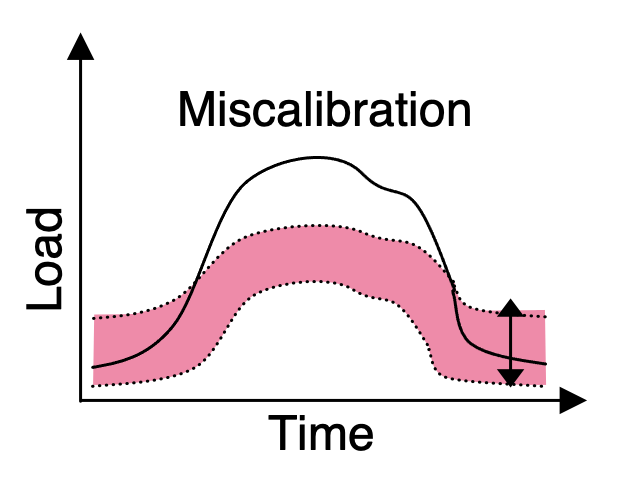}\\
  \textcolor{black}{\rule{3.75cm}{0.4pt}}\\
  {\small Grid effect: reserve risk if narrow, extra cost if inflated.}
};

\node[cell, fill=white, draw=black] (c21) at (\colX, -3.8cm-\rowY) {%
  {\small Uncertainty: calibration holds while intervals tighten.}\\
  \includegraphics[width=.59\columnwidth]{2.png}\\
  \textcolor{black}{\rule{3.75cm}{0.4pt}}\\
  {\small Grid effect: tighter reserves at fixed reliability.}
};

\end{tikzpicture}%
}
\caption{Motivational view of how uncertainty placement and input mismatch may affect interval behavior and grid operation. The embedded curves show actual demand and the prediction interval, where coverage reflects whether the true demand falls inside the interval, calibration reflects agreement between expected and observed coverage, and width reflects the reserve range implied by the interval. Wider intervals may improve reserve safety at higher cost, whereas narrower intervals may reduce cost but increase under-coverage risk.}
\label{fig:intro}
\end{figure}

Earlier studies have addressed covariate shift through two separate design layers. The first layer improves forecasting performance through enhanced preprocessing, feature engineering, and more advanced predictive architectures. The second layer quantifies the uncertainty of the forecast, either through probabilistic prediction inside the model, such as quantile-based and Bayesian neural prediction, or through post-hoc uncertainty estimation, such as residual-based calibration and conformal prediction \Rtwo{\citep{khajeh2022applications}}. Although both layers have been studied, they are most often examined in isolation. Our focus in this work is to connect these layers by treating uncertainty placement as a design choice whose effect depends on both the predictive model family and the degree of train-deployment asymmetry. In other words, rather than asking only how to improve forecasting under covariate shift, we ask whether uncertainty is better added after prediction or learned within the model, and whether that choice changes across statistical, feature-based, sequence-based, attention-based, and pretrained large forecasters when deployment inputs are degraded. Uncertainty placement can thus shape the efficiency of smart-grid decisions. Fig.~\ref{fig:intro} illustrates our design space and the expected effects on load prediction quality.

Motivated by this gap, we introduce a unified forecasting framework that separates preprocessing, prediction architecture, and uncertainty estimation, and treats uncertainty placement as the main design variable. Within this framework, we compare two formulations: modular post-hoc uncertainty, $\Fmod$, and integrated in-model uncertainty, $\Fint$. Both are evaluated with the same model families and the same metrics under paired asymmetric and symmetric settings, which allows us to isolate the effect of uncertainty placement from that of input degradation $(X \neq X')$.

\Rone{Most existing probabilistic forecasting studies propose one uncertainty mechanism for one architecture and assess it on inputs that match the training conditions. Our framework differs in three methodological respects. First, its factorized structure lets any predictive model be paired with either uncertainty placement while the preprocessing and the evaluation stay fixed, so the placement becomes a controlled variable rather than a by-product of the chosen architecture. Second, the paired protocol evaluates both placements on identical test days with degraded and with complete deployment inputs, which separates the effect of placement from the effect of input degradation. Third, the framework carries the interval quality into scheduling mismatch, reserve sizing, and operating cost, so that a placement is judged by its operational consequences and not only by statistical scores.}

\Rtwo{This study also extends our earlier work \citep{alshareeda2025epsr}, which introduced the modular and integrated schemes, compared them on three deep backbones (BiLSTM, BiGRU-LSTM, and TFT) under feature-asymmetric deployment only, and found the preferred placement to depend on the backbone. The present study differs in four respects. It broadens the comparison to seven models from five families: the earlier study used non-deep models only as point-forecast baselines, whereas here SARIMAX, XGBoost, and a pretrained large forecaster in zero-tuned and fine-tuned form each receive both placements. It tests whether the backbone dependence found for three deep models extends across model families, stated as the testable hypotheses $\mathcal{H}_1$-$\mathcal{H}_5$. It adds the symmetric protocol, which the earlier study did not include, and it therefore uses test days for which complete deployment inputs are available. It also maps the interval quality to scheduling, reserve, and cost outcomes, which the earlier study did not address.}

Our main contributions are as follows:
\begin{enumerate}
\item we formulate probabilistic load forecasting under train-deployment asymmetry as a unified framework $F$ that separates preprocessing $\Pi$, predictive mapping $M$, and uncertainty operator $U$\Rone{, so that uncertainty placement becomes a controlled design variable that any predictive model can be paired with}.
\item we define and compare two uncertainty-placement formulations, $\Fmod$ and $\Fint$, across statistical, feature-based, recurrent, attention-based, and pretrained forecasting families\Rone{, extending the three-backbone comparison of \citet{alshareeda2025epsr} to five model families}.
\item we develop model-conditioned hypotheses $(\mathcal{H}_1$-$\mathcal{H}_5)$ to test whether uncertainty placement behaves as a model-dependent effect under train-deployment asymmetry.
\item we introduce a symmetric analysis protocol $(X=X')$ using the same test days to isolate uncertainty-placement effects from input degradation.
\item we connect prediction interval quality to operational grid effects through scheduling mismatch, reserve sizing, and cost-aware implications.
\end{enumerate}

The rest of the paper is organized as follows. Section~\ref{lit} reviews the related literature. Section~\ref{sec:framework} presents our unified framework and formal problem definition. Section~\ref{sim} describes the experimental setup and discusses the simulation results. Section~\ref{conc} concludes the work \Rone{with its limitations and future directions}.

\section{Literature Review}\label{lit}
As deployment data degradation can affect the input space, the predictive models, and the reliability of uncertainty estimates, the existing literature can be organized into \Rone{four} main streams.

\subsection{Data-Centric Mitigation Strategies}
As stated earlier, sensor faults, communication disruptions, and cyber-physical vulnerabilities might affect deployment data quality, completeness, and trustworthiness. Hence, researchers have introduced many approaches to overcome these problems. \Rtwo{\citet{Data_Purification}} formulate a Reinforcement Learning (RL) agent to filter input data based on its contribution to downstream decision-making, i.e., a reshaping of the effective input distribution before it reaches the predictor $M$. \Rone{\citet{stratigakos2025missing} instead combine adaptive robust optimization with adversarial learning, so that the forecasting model's parameters adapt to whichever features are available at deployment; for wind power, their adaptive models match imputation for short gaps and outperform it for longer ones.}

\subsection{Model-Centric Forecasting Strategies}
A large literature focuses on improving the predictive model $M$ itself, assuming that input data are reliable enough. \Rtwo{\citet{kaur2022energy}} survey Deep Learning (DL) architectures for energy forecasting and highlight the transition from classical statistical models to data-driven neural approaches, including recurrent, convolutional, and hybrid models. \Rtwo{\citet{el2025enhancing}} combine autoregressive statistical models with neural networks through a hybrid AutoRegressive Integrated Moving Average (ARIMA)-Long Short-Term Memory (LSTM) formulation for better forecasting. \Rtwo{\citet{pentsos2025hybrid} integrate} LSTM and Transformer components to capture both temporal dependencies and long-range patterns. Other studies explore alternative modeling paradigms. \Rtwo{\citet{Block_FeDL} train} a Bidirectional (Bi)LSTM forecaster under a Federated Learning (FL) scheme with decentralized aggregation, enabling distributed model learning without centralizing data. Robustness-oriented approaches have also been proposed; for example, \citet{Robust_PV1} use RL to adapt the weights of input modalities, improving resilience against corrupted or adversarial data during prediction. \Rtwo{\citet{ozdemir2024long}} evaluates a wide range of statistical and Machine Learning (ML) models for long-term demand forecasting, focusing on performance differences across model classes. In recent work, large-scale pretrained models have been introduced into forecasting tasks. \Rtwo{\citet{zhang2025ultra} adapt} a Generative Pre-trained Transformer (GPT)-based framework for PhotoVoltaic (PV) prediction.

A great body of work has also integrated input handling within the predictive mechanism. Instead of treating preprocessing $\Pi$ as a separate stage, these works design data conditioning and forecasting together \Rtwo{\citep{meisenbacher2022review}}. Following this direction, \citet{sundararajan2022data} introduce a data-quality-aware forecasting framework in which missingness and drift indicators are monitored and used to trigger adaptive forecasting model switching. \Rtwo{\citet{PrivGrid} perform forecasting under secure multi-party computation}, requiring the model to operate on protected data representations. \Rtwo{\citet{Multioutput}} implement imputation and forecasting together through a multi-output formulation, allowing the model to exploit inter-variable dependencies while reconstructing missing values. Along the same lines, \citet{MCSD_Transformer} adopt a Transformer-based architecture that first reconstructs incomplete time series and then performs forecasting within a unified framework. \Rone{At the network scale, \citet{zhao2026hdustgnn} propose a spatiotemporal graph network with mask-aware temporal downsampling that learns from load measurements with missing values, reporting up to 17.4\% error reduction at a 90\% missing rate.}

Despite these advances, most model-centric approaches produce deterministic estimates and focus on accuracy improvements. They do not provide explicit mechanisms for uncertainty representation, nor do they examine how predictive errors propagate under deployment mismatch.

\Rone{\subsection{Transfer Learning and Domain Adaptation}
Transfer learning and domain adaptation address distribution shift by adapting the predictive model to the target conditions. \citet{spencer2025transfer} compare six data-centric transfer-learning strategies for Transformer, Informer, and PatchTST forecasters on building data, and find that transfer helps most when the target building has no data of its own, although the best strategy depends on the available weather features. \citet{brahim2025daf} instead align source and target feature distributions through adversarial domain adaptation, using a Transformer-BiLSTM forecaster for day-ahead load of non-residential buildings. Both families adapt the predictive mapping $M$ while treating the uncertainty operator as fixed or absent. When target data are used, fine-tuning needs labeled data and adversarial adaptation needs at least unlabeled inputs; without target data, transfer assumes that source and target share the same feature space. Our setting differs in two ways. The deployment inputs are reduced in dimension, $X'=\phi(X)$, rather than shifted within the same feature space, and no labeled deployment data are available before operation. Our study is therefore complementary: it asks where the uncertainty operator should sit once $M$ is chosen, and this question applies in the same way to a model that has been adapted by transfer learning. The fine-tuned pretrained forecaster, LLM (FT), is itself a transfer-learning instance in our experiments, which allows a direct comparison with its zero-tuned counterpart in Section~\ref{sim}.}

\subsection{Uncertainty-Centric Forecasting Strategies}
To address the limitations of deterministic forecasting, dedicated research has focused on modeling uncertainty $U$ within the forecasting process $M$. In contrast to data- or model-centric approaches, the aim is to characterize the variability and confidence of predictions, enabling risk-aware decision-making \Rtwo{\citep{khajeh2022applications}}. Existing approaches are categorized based on where uncertainty is introduced in the forecasting system. In post-hoc approaches, uncertainty is modeled after deterministic prediction. For example, \citet{lucas2021probabilistic} generate deterministic forecasts and apply Kernel Density Estimation (KDE) to derive probabilistic output; they follow a modular structure $\Fmod$, where $U$ is appended to an existing predictor $M$.

In contrast, in-model approaches integrate uncertainty within the predictive mechanism \Rtwo{\citep{OZDEMIR2024101311}}. Bayesian formulations are a representative example. \Rtwo{\citet{mahajan2024bayesian} employ} Bayesian Neural Networks (BNNs) to produce probabilistic predictions by learning distributions over model parameters. \citet{brusaferri2022probabilistic} propose a Bayesian Mixture Density Network (BMDN) that infers full conditional output distributions, capturing both aleatoric and epistemic uncertainty in an end-to-end manner. These approaches correspond to $\widetilde{M}$, where prediction and uncertainty estimation are learned together, i.e., $\Fint$. \Rone{\citet{wen2024resilient} extends in-model quantile regression to missing inputs: the regression parameters adapt to the observed missingness pattern, so probabilistic wind power forecasts remain usable without imputation or retraining. \citet{zaballa2025adaptive} update a vector-valued hidden Markov model online, so that probabilistic load forecasts for multiple entities follow changing consumption patterns.} Hybrid approaches combine elements of both paradigms. \Rtwo{\citet{10689489} combine} Gaussian-process-based models and quantile regression techniques to generate probabilistic forecasts, where part of the uncertainty is embedded within the model and part is constructed through distributional outputs. Such methods reflect a mixed formulation in which uncertainty is split between post-hoc and in-model components. \Rtwo{Our earlier study \citep{alshareeda2025epsr} compared the post-hoc and in-model schemes for three deep backbones under feature-asymmetric deployment and found the preferred placement to depend on the backbone; the present study tests this dependence across model families and adds the symmetric protocol and the operational mapping.}

Our review shows that existing studies address separate layers of the forecasting framework without analyzing their interaction. Uncertainty placement is seldom treated as a direct design variable. Our work bridges the gap by analyzing whether uncertainty is better added after prediction or learned within the model, and whether that choice differs across a wide range of predictive families under train-deployment mismatch. Table~\ref{tab:lit_union} summarizes the reviewed studies.

{\footnotesize
\setlength{\tabcolsep}{4pt}
\renewcommand{\arraystretch}{1.05}
\begin{xltabular}{\textwidth}{|p{3.3cm}|c|c|c|l|X|}
\caption{Unified pipeline-aligned classification of forecasting studies across preprocessing ($\Pi$), predictive modeling ($M$), and uncertainty modeling ($U$).}\label{tab:lit_union}\\
\hline
\textbf{Study} & $\boldsymbol{\Pi}$ & $\boldsymbol{M}$ & $\boldsymbol{U}$ & \textbf{Type} & \textbf{Contribution} \\
\hline
\endfirsthead
\multicolumn{6}{l}{\small\tablename~\thetable\ (continued)}\\
\hline
\textbf{Study} & $\boldsymbol{\Pi}$ & $\boldsymbol{M}$ & $\boldsymbol{U}$ & \textbf{Type} & \textbf{Contribution} \\
\hline
\endhead
\hline
\multicolumn{6}{r}{\textit{Continued on next page}}\\
\endfoot
\hline
\endlastfoot
\multicolumn{6}{|l|}{\textit{Data-centric mitigation}} \\
\hline
\citet{Data_Purification} & \checkmark & -- & -- & -- & RL-based data purification for decision-oriented dispatch improvement \\
\Rone{\citet{stratigakos2025missing}} & \Rone{\checkmark} & \Rone{\checkmark} & -- & -- & \Rone{Adaptive robust forecasting whose parameters adapt to the available features} \\
\hline
\multicolumn{6}{|l|}{\textit{Model-centric forecasting}} \\
\hline
\citet{kaur2022energy} & -- & \checkmark & -- & -- & Review of DL forecasting models and their probabilistic extensions \\
\citet{el2025enhancing} & -- & \checkmark & -- & -- & Hybrid ARIMA-LSTM forecasting for EV charging demand \\
\citet{pentsos2025hybrid} & -- & \checkmark & -- & -- & LSTM-Transformer hybrid architecture for load forecasting \\
\citet{Block_FeDL} & -- & \checkmark & -- & -- & Federated BiLSTM forecasting with blockchain-based decentralized aggregation \\
\citet{Robust_PV1} & -- & \checkmark & -- & -- & Robust forecasting via RL-based adaptive weighting under adversarial inputs \\
\citet{ozdemir2024long} & -- & \checkmark & -- & -- & Comparative evaluation of statistical and ML models for long-term demand forecasting \\
\citet{zhang2025ultra} & -- & \checkmark & -- & -- & GPT-based PV forecasting under limited-data conditions \\
\hline
\multicolumn{6}{|l|}{\textit{Joint input handling and forecasting}} \\
\hline
\citet{meisenbacher2022review} & \checkmark & \checkmark & -- & -- & Review of automated forecasting pipelines \\
\citet{sundararajan2022data} & \checkmark & \checkmark & -- & -- & Data-quality-aware forecasting with adaptive model switching under missingness and drift \\
\citet{PrivGrid} & \checkmark & \checkmark & -- & -- & Privacy-preserving forecasting through secure collaborative computation \\
\citet{Multioutput} & \checkmark & \checkmark & -- & -- & Joint imputation and forecasting under data scarcity \\
\citet{MCSD_Transformer} & \checkmark & \checkmark & -- & -- & Transformer-based reconstruction and forecasting for incomplete time series \\
\Rone{\citet{zhao2026hdustgnn}} & \Rone{\checkmark} & \Rone{\checkmark} & -- & -- & \Rone{Mask-aware spatiotemporal graph forecasting from loads with missing values} \\
\hline
\multicolumn{6}{|l|}{\textit{Transfer learning and domain adaptation}} \\
\hline
\Rone{\citet{spencer2025transfer}} & -- & \Rone{\checkmark} & -- & -- & \Rone{Comparison of transfer-learning strategies for Transformer-based building forecasters} \\
\Rone{\citet{brahim2025daf}} & -- & \Rone{\checkmark} & -- & -- & \Rone{Adversarial domain adaptation for day-ahead building load forecasting} \\
\hline
\multicolumn{6}{|l|}{\textit{Uncertainty-centric forecasting}} \\
\hline
\citet{khajeh2022applications} & -- & -- & \checkmark & -- & Survey of probabilistic forecasting and uncertainty-aware decision-making \\
\citet{lucas2021probabilistic} & -- & \checkmark & \checkmark & Modular & Post-hoc probabilistic forecasting via KDE-based uncertainty mapping \\
\citet{mahajan2024bayesian} & -- & \checkmark & \checkmark & Integrated & BNN for probabilistic building-energy demand prediction \\
\citet{brusaferri2022probabilistic} & -- & \checkmark & \checkmark & Integrated & BMDN for conditional probabilistic load forecasting \\
\Rone{\citet{wen2024resilient}} & -- & \Rone{\checkmark} & \Rone{\checkmark} & \Rone{Integrated} & \Rone{Adaptive quantile regression resilient to missing inputs} \\
\Rone{\citet{zaballa2025adaptive}} & -- & \Rone{\checkmark} & \Rone{\checkmark} & \Rone{Integrated} & \Rone{Online adaptive multi-task probabilistic load forecasting} \\
\citet{10689489} & -- & \checkmark & \checkmark & Both & Combined Gaussian-process and quantile-based uncertainty modeling for load forecasting \\
\Rtwo{\citet{alshareeda2025epsr}} & \Rtwo{\checkmark} & \Rtwo{\checkmark} & \Rtwo{\checkmark} & \Rtwo{Both} & \Rtwo{Both placements for three deep backbones under feature-asymmetric deployment} \\
\hline
\textbf{Ours} & \checkmark & \checkmark & \checkmark & Both & Model-dependent analysis of both placements across five families, with a paired symmetric protocol and operational cost mapping \\
\end{xltabular}}

\section{Unified System Model for Uncertainty Placement under Train-Deployment Asymmetry}
\label{sec:framework}
\begin{figure}[!htbp]
    \centering
    \includegraphics[width=\columnwidth]{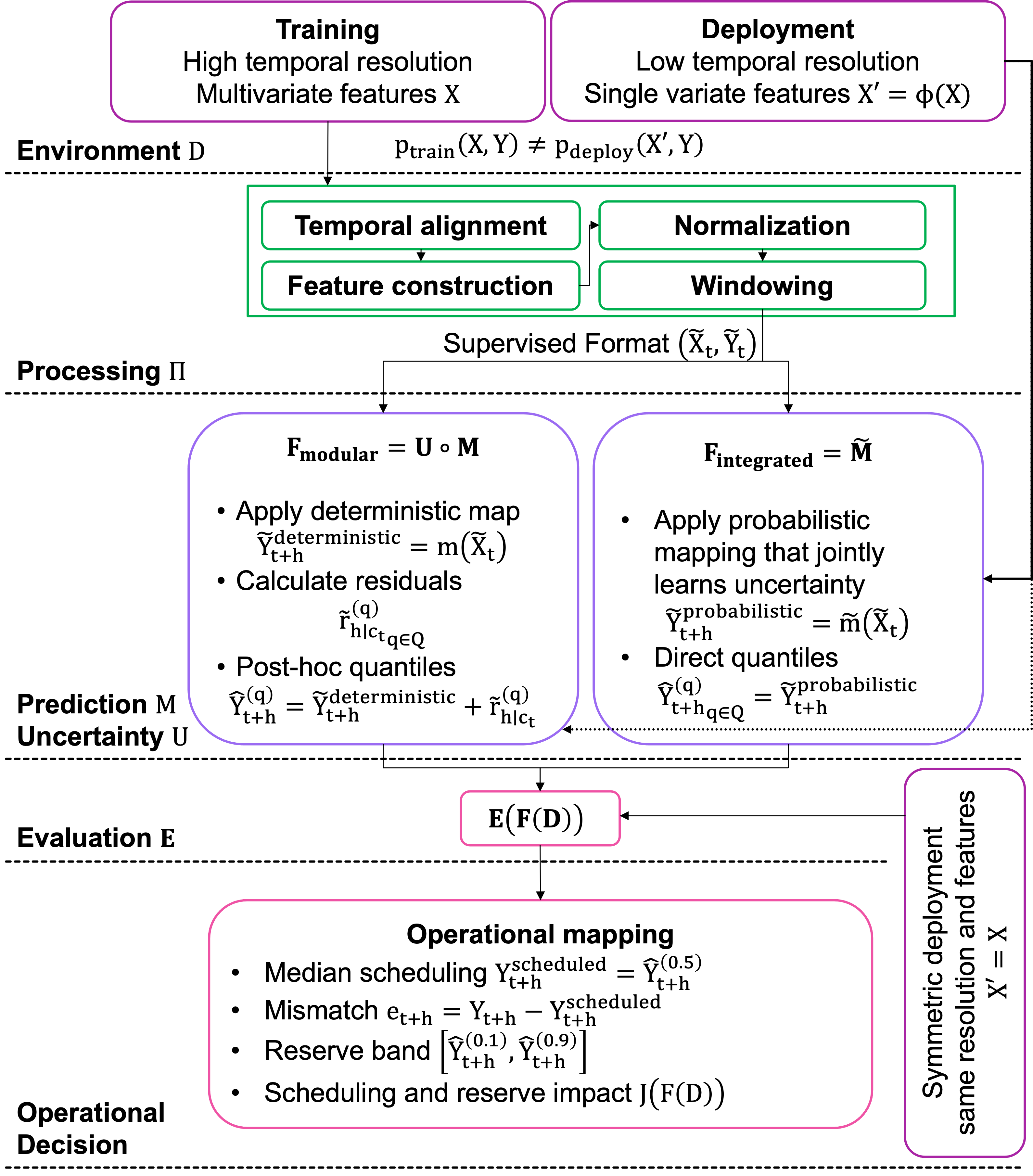}
    \caption{Unified forecasting-decision framework for uncertainty placement under train-deployment asymmetry ($X\!\neq\!X'$). The workflow is organized into five phases: forecasting environment, preprocessing, prediction with uncertainty placement, evaluation, and operational decision layer. A symmetric case $(X\!=\!X')$ is included at the evaluation phase to isolate the effect of uncertainty placement from that of train-deployment mismatch.}\label{fig:uq_operator_detail}
\end{figure}

We formalize in this section the forecasting-decision system used to study uncertainty placement under train-deployment asymmetry. Our objective is to isolate how the location of uncertainty within the forecasting system affects both forecast quality and grid operation. Fig.~\ref{fig:uq_operator_detail} illustrates the proposed unified framework. We define the forecasting system as
\begin{equation}
F(D) = (U \circ M \circ \Pi)(D),
\end{equation}
where $D$ is the forecasting environment, $\Pi$ is the preprocessing operator, $M$ is the prediction model, and $U$ is the uncertainty operator. The composition symbol $\circ$ denotes sequential application. The output is evaluated through an operational decision process $J(F(D))$ that controls grid decision-making. Below we explain the details of our framework stages.

\subsection{Forecasting Environment \texorpdfstring{$D$}{D}}\label{d}
Our raw forecasting environment $D$ is a public energy dataset from the 2025 Competition on Electric Energy Consumption Forecast \Rtwo{\citep{gomes_2024_14275645}}. The dataset comprises high-resolution multivariate measurements collected from a commercial smart building and includes electrical, environmental, and behind-the-meter PV readings. $D$ provides the raw observational basis from which both the training $(X,Y)$ and deployment $(X',Y)$ representations are derived.
At time $t$, the raw observed measurement vector $(x_t\in X)$ is defined as
\begin{equation}
x_t = \{V_t, I_t, T_t, P^{\mathrm{PV}}_t\},
\end{equation}
where $V_t$ denotes voltage, $I_t$ current, $T_t$ temperature, and $P^{\mathrm{PV}}_t$ PV generation. We want to predict the future load demand $P$ over a horizon $H$, i.e.,
\begin{equation}\label{equ}
Y_t = \{y_{t+1}=P_{t+1}, \dots, y_{t+H}=P_{t+H}\}.
\end{equation}
During deployment, the competition imposed a mismatch of the form
\begin{equation}
p_{\mathrm{train}}(X,Y) \neq p_{\mathrm{deploy}}(X',Y),
\end{equation}
where $X'=\phi(X)$ is a reduced deployment input that is subject to feature restriction, temporal misalignment, or both.

\subsection{Preprocessing Operator \texorpdfstring{$\Pi$}{Pi}}\label{p}
The operator $\Pi$ maps the raw forecasting environment $D$ into a supervised representation $\widetilde{D}$ suitable for forecasting. It consists of four main components. First, $\Pi_{\mathrm{align}}$ aligns the temporal resolution of the training and deployment measurements. Next, $\Pi_{\mathrm{feature}}$ constructs causal predictors by transforming the raw observations $x_t$ into an informative input representation $X$ that includes lagged variables, temporal averages, and calendar descriptors such as hour-of-day ($\mathrm{hod}$) and day-of-week ($\mathrm{dow}$). This step is essential because the train-deployment mismatch studied in this work arises at the level of the engineered input representation, where deployment constraints induce a reduced feature space $X'=\phi(X)$ that alters both predictive performance and uncertainty behavior. Then, $\Pi_{\mathrm{normalize}}$ scales the constructed predictors using statistics estimated from the training data only. Last, $\Pi_{\mathrm{window}}$ forms supervised input-target pairs using a context window of length $L$ and forecast horizon $H$.
In total, $\Pi$ transforms $D$ into the supervised representation $\widetilde{D}$, where each sample consists of a causal input window
\begin{equation}
\widetilde{X}_t = [\tilde{x}_{t-L+1}, \dots, \tilde{x}_t]
\end{equation}
and its corresponding target
\begin{equation}
\widetilde{Y}_t = Y_t = \{y_{t+1}=P_{t+1}, \dots, y_{t+H}=P_{t+H}\}.
\end{equation}

\subsection{Prediction \texorpdfstring{$M$}{M} and Uncertainty \texorpdfstring{$U$}{U} Operators}\label{sec:models}
The supervised representation $\widetilde{D}=\{\widetilde X, \widetilde Y\}$, which is formed by $\Pi$, passes through the forecasting stage. Each causal input window $\widetilde{X}_t$ is mapped to a prediction \Rtwo{$\hat{Y}_{t+h}$} of the future load $\widetilde{Y}_t$. In our framework, two operators govern this stage: the predictive mapping $M$, which produces the forecast, and the uncertainty operator $U$, which determines how prediction uncertainty is represented. We treat the relative placement of $U$ with respect to $M$ as the main design variable, i.e., we examine
$\mathrm{Effect}(U)\mid (X \rightarrow X', M)$ under the following two formulations. All other components of the pipeline are kept as consistent as possible across the two formulations.

\subsubsection{Modular Formulation: Post-hoc Uncertainty}
As can be seen in Fig.~\ref{fig:uq_operator_detail}, under the modular formulation,
\begin{equation}
\Fmod = U \circ M,
\end{equation}
the prediction is realized by a deterministic forecasting model $m\in M$ from any considered model family. The model $m$ is trained on the preprocessed training vectors to minimize the deterministic forecasting loss
\begin{equation}
L_{\mathrm{deterministic}}(\theta)=\frac{1}{|\widetilde{D}_{\mathrm{train}}|}\sum_{t \in \widetilde{D}_{\mathrm{train}}}
\ell\!\left(\widetilde Y_t, m(\widetilde{X}_t)\right),
\end{equation}
where $\ell(\cdot)$ is a squared-error loss and $\theta$ is the set of trainable parameters of $m$. The deterministic forecast at horizon step $h$ is
\begin{equation}
\hat{Y}^{\mathrm{det}}_{t+h} = m(\widetilde{X}_t).
\end{equation}
Once $m$ is fitted on $\widetilde{D}_{\mathrm{train}}$, uncertainty is appended through a post-hoc operator $U$ estimated from validation residuals. For each validation sample in $\widetilde{D}_{\mathrm{validate}}$, the residual at horizon step $h$ is
\begin{equation}
r_{h \mid c_t}=\widetilde{Y}_{t+h}-\hat{Y}^{\mathrm{det}}_{t+h},
\end{equation}
where $c_t$ denotes the contextual information available at time $t$, such as hour-of-day ($\mathrm{hod}$) or day-of-week ($\mathrm{dow}$). The residuals are then grouped according to $c_t$ and summarized using empirical quantiles $\hat{r}^{(q)}_{h \mid c_t}$ with $q \in Q$.

As a result, during deployment, the final probabilistic forecast is constructed as
\begin{equation}
\hat{Y}^{(q)}_{t+h}=\hat{Y}^{\mathrm{det}}_{t+h}+\hat{r}^{(q)}_{h \mid c_t}.
\end{equation}
Thus, uncertainty is not learned within the prediction; rather, it is appended afterward using the residual behavior observed on validation data. Algorithm~\ref{alg:formulation1} summarizes the $\Fmod$ formulation.

\begin{algorithm}[!htbp]
\caption{Modular Post-hoc Uncertainty via Contextual Residual Quantiles}
\label{alg:formulation1}
\begin{algorithmic}[1]
\Require Data ($D_{\mathrm{train}}$, $D_{\mathrm{validate}}$, $D_{\mathrm{deploy}}$); Preprocessing $\Pi(\cdot)$; Input Window $L$; Forecasting Horizon $H$; Quantile Set $Q$; Deterministic Model Set $M$.

\State $\widetilde{D} \gets \Pi(D_{\mathrm{train}}, D_{\mathrm{validate}}, D_{\mathrm{deploy}})$

\ForAll{$m \in M$}
    \State Train $m$ on $\widetilde{D}_{\mathrm{train}}$.
    \State Generate forecasts on $\widetilde{D}_{\mathrm{validate}}$.
    \State Compute validation residuals $r_{h \mid c_t}$ for $h=1,\dots,H$.
    \State Group the residuals according to context $c_t$ and estimate empirical quantiles $\hat{r}^{(q)}_{h \mid c_t}$ for each $q \in Q$.
    \State Initialize the rollout state from the last available context window in $\widetilde{D}_{\mathrm{deploy}}$.
    \For{$h=1$ to $H$}
        \State Form the causal input window $\widetilde{X}_t$.
        \State Extract deployment context $c_t$ from the current rollout step.
        \State $\hat{Y}^{\mathrm{det}}_{t+h} \gets m(\widetilde{X}_t)$.
        \ForAll{$q \in Q$}
            \State $\hat{Y}^{(q)}_{t+h} \gets \hat{Y}^{\mathrm{det}}_{t+h} + \hat{r}^{(q)}_{h \mid c_t}$.
        \EndFor
        \State Update the rollout state using $\hat{Y}^{\mathrm{det}}_{t+h}$.
    \EndFor
\EndFor
\end{algorithmic}
\end{algorithm}

\subsubsection{Integrated Formulation: In-model Uncertainty}
Under the integrated formulation, Fig.~\ref{fig:uq_operator_detail},
\begin{equation}
\Fint = \widetilde{M},
\end{equation}
the uncertainty is learned within the prediction model itself rather than appended afterwards. Let $M_{\mathrm{prob}} \subseteq M$ be the subset of forecasting models that produce probabilistic outputs. Each $m \in M_{\mathrm{prob}}$ maps the causal input window $\widetilde{X}_t$ to a set of forecast quantiles over the prediction horizon $H$.
The model $m$ is trained with direct quantile learning to minimize the loss
\begin{equation}
L_{\mathrm{probabilistic}}(\theta)=\frac{1}{|\widetilde{D}_{\mathrm{train}}|}\sum_{t \in \widetilde{D}_{\mathrm{train}}}\sum_{h=1}^{H}\sum_{q \in Q}
\rho_q\!\left(\widetilde{Y}_{t+h}-\hat{Y}^{(q)}_{t+h}\right),
\end{equation}
where $\rho_q(u)=\max(qu,(q-1)u)$ is the pinball loss and $\theta$ is the set of trainable parameters of $m$. During deployment, $m$ generates the probabilistic forecast as
\begin{equation}
\{\hat{Y}^{(q)}_{t+h}\}_{q \in Q}=m(\widetilde{X}_t).
\end{equation}
The median prediction $\hat{Y}^{(0.5)}_{t+h}$ is used as the central deterministic estimate whenever a single operational forecast is required. Algorithm~\ref{alg:formulation2} summarizes the $\Fint$ formulation.

\begin{algorithm}[!htbp]
\caption{Integrated In-model Uncertainty via Direct Probabilistic Prediction}
\label{alg:formulation2}
\begin{algorithmic}[1]
\Require Data ($D_{\mathrm{train}}$, $D_{\mathrm{validate}}$, $D_{\mathrm{deploy}}$); Preprocessing $\Pi(\cdot)$; Input Window $L$; Forecasting Horizon $H$; Quantile Set $Q$; Probabilistic Model Set $M_{\mathrm{prob}}$.

\State $\widetilde{D} \gets \Pi(D_{\mathrm{train}}, D_{\mathrm{validate}}, D_{\mathrm{deploy}})$

\ForAll{$m \in M_{\mathrm{prob}}$}
    \State Train probabilistic model $m$ on $\widetilde{D}_{\mathrm{train}}$ to output $\{\hat{Y}^{(q)}_{t+h}\}_{q \in Q,\; h=1,\dots,H}$.
    \State Initialize the rollout state from the last available context window in $\widetilde{D}_{\mathrm{deploy}}$.
    \For{$h=1$ to $H$}
        \State Form the causal input window $\widetilde{X}_t$.
        \State $\{\hat{Y}^{(q)}_{t+h}\}_{q \in Q} \gets m(\widetilde{X}_t)$.
        \State Enforce non-crossing quantiles if needed.
        \State Update the rollout state using $\hat{Y}^{(0.5)}_{t+h}$.
    \EndFor
\EndFor
\end{algorithmic}
\end{algorithm}

The two formulations are evaluated across diverse forecasting families in Section~\ref{sim} to examine uncertainty placement as a model-dependent effect rather than a property of a single predictive architecture. This evaluation is represented by $E(F(D))$, with formal metric definitions given in Subsection~\ref{sec:metrics}.

\subsection{Operational Mapping and Decision Interpretation}
The forecast output $F(D)$ consists of the target $Y_{t+h}$ and its probabilistic prediction $\hat{Y}^{(q)}_{t+h}$. Since $Y_{t+h}$ corresponds to future demand $P_{t+h}$ and $\hat{Y}^{(q)}_{t+h}$ is the $q$-th predictive quantile $\hat{P}^{(q)}_{t+h}$, the forecast guides two main grid decisions for day-ahead operation: demand scheduling and reserve allocation.

For day-ahead scheduling at horizon step $h$, the scheduled demand is the median forecast,
\begin{equation}\label{demand}
P^{\mathrm{scheduled}}_{t+h} = \hat{P}^{(0.5)}_{t+h}.
\end{equation}
The mismatch $e_{t+h}$ between the scheduled demand in \eqref{demand} and the actual demand $P_{t+h}$ shows how far the schedule is from reality. To reduce $e_{t+h}$ and absorb forecast uncertainty, the reserve band
\begin{equation}\label{band}
[\hat{P}^{(0.1)}_{t+h}, \hat{P}^{(0.9)}_{t+h}]
\end{equation}
is allocated. The joint effect of scheduling and reserve allocation is captured by the downstream objective
\begin{equation}\label{eq:J}
J(F(D)) = J_{\mathrm{scheduled}}(e_{t+h}) + J_{\mathrm{reserve}}(\eqref{band}).
\end{equation}
A detailed cost-oriented formulation is presented in Section~\ref{sim}, where both terms are expressed as scheduling and reserve costs.

\subsection{Hypotheses on Uncertainty Placement}\label{hypotheses}
Having defined the system model, we state the hypotheses on the expected behavior of the two uncertainty formulations under train-deployment asymmetry across diverse forecasting mechanisms.

\begin{hypothesis}[Robustness under Asymmetry]\leavevmode\\\label{h1}
Under train-deployment asymmetry $(X \rightarrow X')$, $\Fmod$ is expected to provide more reliable probabilistic forecasts than $\Fint$ for a broad class of $M$. Let $\succ$ mean better; then
\begin{equation}
E(\Fmod(D))\succ E(\Fint(D)).
\end{equation}
\end{hypothesis}

\begin{hypothesis}[Sensitivity to Deployment Shift]\leavevmode\\\label{h2}
Under train-deployment asymmetry $(X \rightarrow X')$, uncertainty learned within $\widetilde{M}$ is expected to be more shift-sensitive than post-hoc uncertainty $(U\circ M)$. Let $\Delta_{\mathrm{shift}}E(F)$ represent the difference between asymmetric and symmetric evaluations; then, for a broad class of $M$,
\begin{equation}
\left|\Delta_{\mathrm{shift}}E(\Fint)\right|
>
\left|\Delta_{\mathrm{shift}}E(\Fmod)\right|.
\end{equation}
\end{hypothesis}

\begin{hypothesis}[Representation-Uncertainty Coupling]\leavevmode\\\label{h3}
For representation-driven $M$ architectures, $\Fint$ may produce sharper interval widths $W(\cdot)$ than $\Fmod$, i.e.,
\begin{equation}
W(\Fint(D))<W(\Fmod(D)).
\end{equation}
\end{hypothesis}

\begin{hypothesis}[Calibration-Sharpness Tradeoff]\leavevmode\\\label{h4}
For some $M$ architectures, calibration quality $C(\cdot)$ under $\Fint$ may arise through interval $W(\cdot)$ expansion rather than better uncertainty alignment, i.e.,
\begin{equation}
\begin{aligned}
(W(\Fint)> &W(\Fmod))\Rightarrow\\
&(C(\Fint)>C(\Fmod)).
\end{aligned}
\end{equation}
\end{hypothesis}

\begin{hypothesis}[Persistence under Symmetry]\leavevmode\\\label{h5}
For all $M$ classes, removing the train-deployment asymmetry $(X\!=\!X')$ does not cancel the effect of uncertainty placement on performance, i.e.,
\begin{equation}
E(\Fmod(D))\neq E(\Fint(D)).
\end{equation}
\end{hypothesis}

Our hypotheses treat uncertainty placement as a design variable whose behavior depends on both deployment conditions and the model family. Their validity is examined in Section~\ref{sim}.

\section{Simulation and Results}\label{sim}
\subsection{Experimental Setup}
We evaluate uncertainty placement using two paired protocols: asymmetric and symmetric deployment. Both use the same model families, uncertainty formulations, test days, and metrics. \Rtwo{Each model is trained once per protocol, because the protocols differ in resolution; within a protocol, the modular and the integrated placement share the same backbone, features, and training data, so the placement comparison is always made under identical conditions.} The experiments use the datasets $D$ provided by the competition introduced in Subsection~\ref{d}. $D$ has two subsets, $D_1$ and $D_2$, both available at 5-minute resolution. $D_1$ is used for training. $D_2$ is split into validation and test data. All $D_2$ samples except Dec.~24 and Dec.~30, 2024 are used for validation, whereas these two days are kept for testing.
In the asymmetric protocol, the two days are degraded before testing. The training representation is
\begin{equation}
X=\{t, T, V, I, P^{\mathrm{PV}}, P\},
\end{equation}
whereas deployment is limited to
\begin{equation}
X'=\{t, T\},
\end{equation}
with causal time features. \Rtwo{The unavailable channels (voltage, current, and PV generation) and the load lags derived from them are filled at deployment with their hour-of-day means computed on $D_1$, so no test-day information is used.} The test resolution is also reduced to hourly, giving a one-day-ahead horizon of $H=24$. In the symmetric protocol, the same days are tested without feature removal or temporal downsampling, so that $X=X'$. The paired design keeps the test period fixed while separating input mismatch from uncertainty placement.

The predictive mapping $M$ is represented by seven models selected to cover distinct forecasting mechanisms. SARIMAX is used as a statistical baseline with explicit temporal structure. XGBoost represents feature-based ML. BiLSTM and BiGRU-LSTM represent recurrent sequence models with bidirectional temporal encoding. TFT represents attention-based DL forecasting with native probabilistic outputs. The pretrained forecaster, Chronos-T5-small \citep{ansari2024chronos}, is included in Zero-Tuned form, LLM (ZT), and Fine-Tuned form, LLM (FT), \Rone{in which all weights of the same pretrained model are fine-tuned on $D_1$}, to test whether task adaptation changes uncertainty behavior. Such diversity is intentional because uncertainty placement may not behave the same way across $M$. For each model, $\Fmod$ uses post-hoc residual calibration, while $\Fint$ uses direct probabilistic prediction whenever supported by the model family.

\Rtwo{\subsection{Implementation Details and Reproducibility}\label{sec:impl}
Table~\ref{tab:config} lists the architecture, the main hyperparameters, and the number of trainable parameters of every model under both protocols. The recurrent models use a 24-hour input window and are trained with the Adam optimizer on the mean squared error (point model) or the pinball loss over the quantiles $\{0.1,0.5,0.9\}$ (probabilistic model). The last 10\% of $D_1$ is held out for early stopping, which restores the best weights, and the learning rate is halved when the validation loss stalls. XGBoost uses the same early-stopping split. Hyperparameters are fixed in advance rather than tuned per placement, and within each protocol the modular and the integrated variant of a model share the same backbone configuration, so any difference between them reflects the uncertainty placement rather than model capacity. All runs use the random seed 42. The scripts for preprocessing, training, uncertainty placement, evaluation, and the cost mapping are available at \url{https://github.com/sarahalshareeda/uncertainty-placement}, archived at \href{https://doi.org/10.5281/zenodo.23005836}{doi:10.5281/zenodo.23005836}.

\begin{table*}[!htbp]
\centering
\caption{Architecture, hyperparameters, and trainable parameters of the evaluated models. Where the two protocols differ, the symmetric (5-minute) setting is given first and the asymmetric (hourly) setting second. Within each protocol, the modular and the integrated placement use the same configuration.}
\label{tab:config}
\footnotesize
\setlength{\tabcolsep}{4pt}
\renewcommand{\arraystretch}{1.1}
\begin{tabularx}{\textwidth}{|l|p{4.6cm}|X|p{2.3cm}|}
\hline
\textbf{Model} & \textbf{Architecture} & \textbf{Main hyperparameters} & \textbf{Parameters} \\
\hline
SARIMAX & Seasonal ARIMA with exogenous inputs; Gaussian quantiles for $\Fint$ & order $(1,0,1)$, no seasonal term / order $(2,0,2)$, seasonal $(1,0,0)_{24}$, refit every 24\,h; L-BFGS, up to 50 / 80 iterations & 14 / 11 exogenous inputs \\
\hline
XGBoost & Gradient-boosted regression trees; one quantile-loss model per quantile for $\Fint$ & learning rate 0.03, max depth 6, subsample 0.9, column subsample 0.9, min child weight 1; early stopping after 120 (point) or 100 (quantile) rounds & 171 / 429 trees (point model) \\
\hline
BiLSTM & BiLSTM(256), dropout 0.3, BiLSTM(128), dense output & input window 288 steps; batch 32; Adam, learning rate $10^{-3}$; up to 60 / 50 epochs, patience 6 / 5; output: all 288 steps / one step & 1.29\,M / 1.21\,M (point model) \\
\hline
BiGRU-LSTM & BiGRU(256), dropout 0.3, LSTM(128), dense output & input window 288 steps; batch 32; Adam, learning rate $10^{-3}$; up to 50 epochs, patience 5 & 0.75\,M \\
\hline
TFT & Temporal Fusion Transformer, one LSTM layer, 2 attention heads; quantile regression head for $\Fint$ & hidden size 8 / 16; dropout 0.2; batch 16; Adam, learning rate $3\times10^{-4}$; up to 8 / 20 epochs, patience 3 / 4; input/output 288/1 / 24/24 steps & 22.2\,K / 39.4\,K \\
\hline
LLM (ZT) & Chronos-T5-small, pretrained, no task training & 24-hour context; 40 sample paths per forecast & 46\,M \\
\hline
LLM (FT) & Chronos-T5-small, all weights fine-tuned on $D_1$ (AutoGluon) & 1000 fine-tuning steps; learning rate $10^{-5}$; 24-hour context; fine-tuning time 34\,min / 21\,min on one T4 GPU & 46\,M \\
\hline
\end{tabularx}
\end{table*}}

\subsection{Evaluation Metrics}\label{sec:metrics}
Performance is evaluated along three complementary dimensions: deterministic accuracy, interval quality, and distributional accuracy. The same metrics are applied under both asymmetric and symmetric protocols so that uncertainty placement can be compared on a common evaluation basis.

\subsubsection{Deterministic Accuracy}
Deterministic accuracy is measured using the Mean Absolute Error (MAE):
\begin{equation}
\MAE = \frac{1}{N} \sum_{t} \left| P_{t+h} - \hat{P}_{t+h} \right|.
\end{equation}
For probabilistic forecasts, the median prediction $\hat{P}^{(0.5)}_{t+h}$ is used as the point estimate.

\subsubsection{Interval Quality}
Interval quality is evaluated in terms of calibration $C(\cdot)$ and sharpness. For each horizon step $h$, the nominal 80\% prediction interval is formed from the 0.1 and 0.9 predictive quantiles as
\begin{equation}\label{bound}
[\mathrm{Lo}_{t+h}, \mathrm{Up}_{t+h}]
=
[\hat{P}^{(0.1)}_{t+h}, \hat{P}^{(0.9)}_{t+h}],
\end{equation}
where $\mathrm{Lo}_{t+h}$ and $\mathrm{Up}_{t+h}$ are the lower and upper limits of the prediction interval at time $t+h$. Calibration $C(\cdot)$ is measured using the Prediction Interval Coverage Probability (PICP):
\begin{equation}
\PICP = \frac{1}{N} \sum_{t} \mathbb{I}\big(P_{t+h} \in \eqref{bound}\big),
\end{equation}
and by its absolute deviation from the nominal coverage,
\begin{equation}
\Dcov = |\PICP - 0.8|.
\end{equation}
Sharpness is measured using the Mean Prediction Interval Width $W(\cdot)$:
\begin{equation}
\MPIW = \frac{1}{N} \sum_{t} (\mathrm{Up}_{t+h} - \mathrm{Lo}_{t+h}).
\end{equation}
Lower $\Dcov$ indicates better calibration, whereas lower $\MPIW$ indicates sharper intervals.

\subsubsection{Distributional Accuracy}
Distributional accuracy is evaluated using the Quantile Score (QS). For quantile level $q$, the score is
\begin{equation}
\QS_q = \frac{1}{N} \sum_{t}
\max \big( q (P_{t+h} - \hat{P}^{(q)}_{t+h}), (q-1)(P_{t+h} - \hat{P}^{(q)}_{t+h}) \big).
\end{equation}
The overall score is the average across the evaluated quantiles:
\begin{equation}
\QS = \frac{1}{3} \sum_{q \in \{0.1,\,0.5,\,0.9\}} \QS_q.
\end{equation}

We summarize performance through the evaluation operator
\begin{equation}
E(F) = \big( \MAE, \Dcov, \MPIW, \QS \big),
\end{equation}
which captures point accuracy, calibration error, interval width, and distributional quality. This $E(F)$ is used throughout the paper to compare modular and integrated uncertainty under both asymmetric and symmetric settings.

\subsection{Asymmetric Results}
We compare $\Fmod$ and $\Fint$ under train-deployment asymmetry using the metrics in Subsection~\ref{sec:metrics}. The results are given in Table~\ref{tab:main_results}, and Fig.~\ref{fig:ablation_shift}a shows the coverage-width behavior. Three patterns appear across the $M$ classes:
\begin{itemize}
\item $\Fmod$ gives better probabilistic performance for SARIMAX and XGBoost. In SARIMAX, MAE is unchanged, but $\Fint$ increases $\Dcov$ from $0.258$ to $0.717$ while reducing $\MPIW$ from $1140.59$ to $165.90$. In XGBoost, all metrics degrade under $\Fint$.
\item $\Fint$ gives narrower but under-calibrated intervals for BiLSTM, BiGRU-LSTM, and TFT. In BiGRU-LSTM, $\MPIW$ drops from $1218.43$ to $87.52$, while $\Dcov$ increases from $0.133$ to $0.800$, consistent with $\mathcal H$~\ref{h3}.
\item Pretrained large models improve calibration through interval expansion. In LLM (ZT), $\Dcov$ decreases from $0.425$ to $0.012$, while $\MPIW$ increases from $957.26$ to $2155.41$. In LLM (FT), $\Dcov$ decreases from $0.300$ to $0.154$, while $\MPIW$ increases from $972.74$ to $1129.17$, consistent with $\mathcal H$~\ref{h4}.
\end{itemize}

Across the seven model families, $\Fmod$ reduces the mean $\Dcov$ by $54.2\%$ and the mean QS by $52.5\%$ relative to $\Fint$, whereas $\Fint$ reduces the mean $\MPIW$ by $31.6\%$. Thus, $\Fmod$ is more reliable on average under $X\rightarrow X'$, while $\Fint$ often achieves sharper intervals at the cost of calibration quality. The asymmetric results support $\mathcal H$~\ref{h1} and motivate the symmetric evaluation in Subsection~\ref{sec:symmetric}. \Rone{The zero-tuned and fine-tuned pretrained forecasters also serve as a transfer-learning comparison. Fine-tuning the same pretrained model on $D_1$ reduces the MAE from $595.87$ to $573.77$ and the modular calibration error from $0.425$ to $0.300$. It also halves the interval inflation of the integrated variant, whose width falls from $2155.41$ to $1129.17$ while its calibration error rises from $0.012$ to $0.154$. Adaptation therefore improves both placements, but it does not remove the gap between them: the modular variant remains narrower and the integrated variant remains better calibrated through wider intervals.}

\begin{table}[!htbp]
\centering
\caption{Performance comparison of modular and integrated uncertainty across model families. Lower is better for MAE, $\Dcov$, $\MPIW$, and QS.}
\label{tab:main_results}
\footnotesize
\setlength{\tabcolsep}{5pt}
\renewcommand{\arraystretch}{1.1}
\begin{tabular}{|p{1.9cm}|l|w{r}{1.55cm}|w{r}{1.55cm}|w{r}{1.55cm}|w{r}{1.75cm}|}
\hline
 &  & \multicolumn{1}{c|}{\textbf{Deterministic}} & \multicolumn{2}{c|}{\textbf{Interval}} & \multicolumn{1}{c|}{\textbf{Distributional}} \\
\cline{3-6}
\textbf{Model} & \textbf{Formulation} & \multicolumn{1}{c|}{MAE} & \multicolumn{1}{c|}{$\Dcov$} & \multicolumn{1}{c|}{$\MPIW$} & \multicolumn{1}{c|}{QS} \\
\hline
\multirow{2}{*}{SARIMAX} & Modular & \textbf{923.99} & \textbf{0.258} & 1140.59 & \textbf{197.55} \\
& Integrated & \textbf{923.99} & 0.717 & \textbf{165.90} & 440.64 \\
\hline
\multirow{2}{*}{XGBoost} & Modular & \textbf{212.80} & \textbf{0.154} & \textbf{368.57} & \textbf{43.82} \\
& Integrated & 430.19 & 0.342 & 757.66 & 122.69 \\
\hline
\multirow{2}{*}{BiLSTM} & Modular & 1089.77 & \textbf{0.133} & 1217.83 & \textbf{172.11} \\
& Integrated & \textbf{1043.39} & 0.779 & \textbf{138.44} & 502.26 \\
\hline
\multirow{2}{*}{BiGRU-LSTM} & Modular & \textbf{1110.87} & \textbf{0.133} & 1218.43 & \textbf{172.13} \\
& Integrated & 1301.21 & 0.800 & \textbf{87.52} & 638.09 \\
\hline
\multirow{2}{*}{TFT} & Modular & 1045.03 & \textbf{0.238} & 937.43 & \textbf{169.37} \\
& Integrated & \textbf{1005.19} & 0.779 & \textbf{224.50} & 469.13 \\
\hline
\multirow{2}{*}{LLM (ZT)} & Modular & \textbf{595.87} & 0.425 & \textbf{957.26} & 234.99 \\
& Integrated & \textbf{595.87} & \textbf{0.012} & 2155.41 & \textbf{173.35} \\
\hline
\multirow{2}{*}{LLM (FT)} & Modular & \textbf{573.77} & 0.300 & \textbf{972.74} & 225.15 \\
& Integrated & \textbf{573.77} & \textbf{0.154} & 1129.17 & \textbf{209.50} \\
\hline
\end{tabular}
\end{table}

\subsection{Symmetric Results}\label{sec:symmetric}
\begin{figure*}[!htbp]
    \centering
    \includegraphics[width=\linewidth]{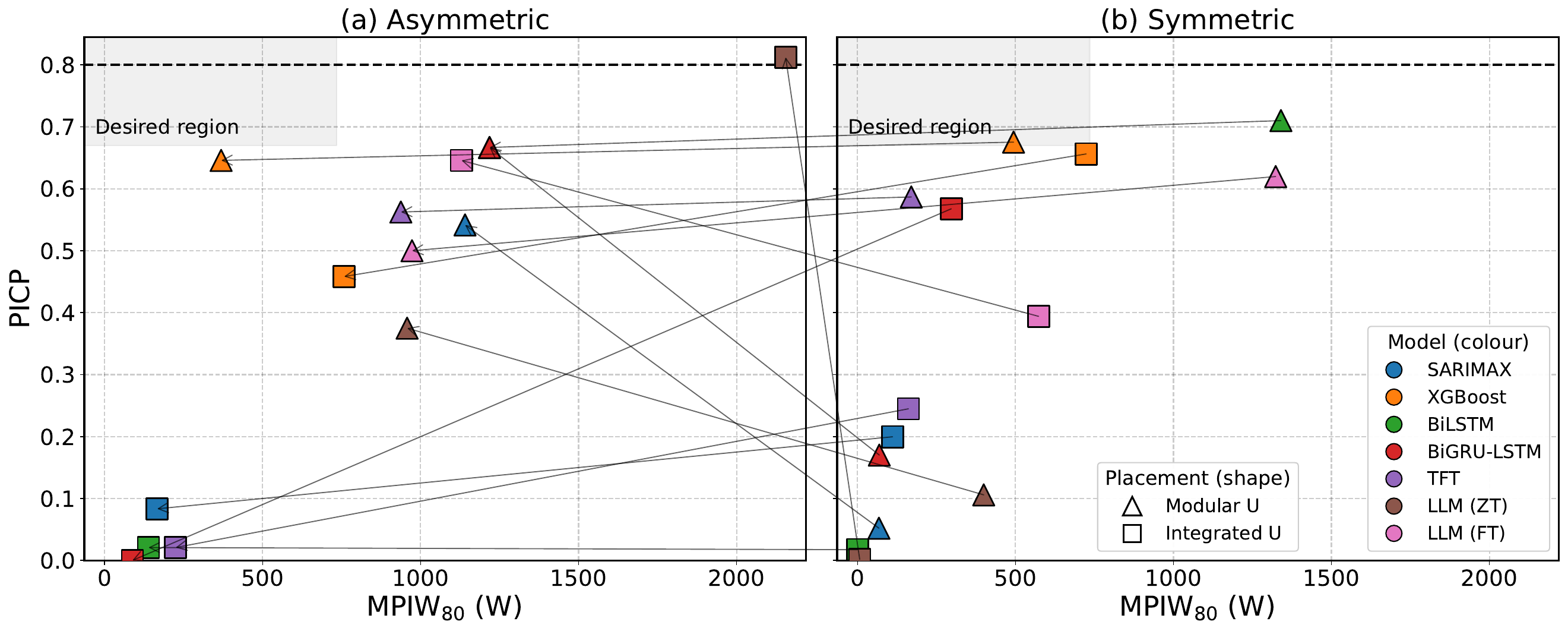}
    \caption{Coverage-width behavior under (a) the asymmetric and (b) the symmetric protocol. Each marker is one model (color) and placement (shape); arrows link the two positions of the same configuration. The dashed line marks the nominal coverage of 0.8, and the shaded area marks the desired region of high coverage with narrow intervals. Horizontal differences show the change in interval width and vertical differences the change in empirical coverage between the protocols.}
    \label{fig:ablation_shift}
\end{figure*}

To isolate uncertainty placement from input mismatch, we evaluate all models under a symmetric setting with $X=X'$; $\Pi$, $M$, and $E(F)$ are unchanged, so the observed differences reflect $\mathrm{Effect}(U)\mid M$. Table~\ref{tab:delta_results} and Fig.~\ref{fig:ablation_shift} show that removing the asymmetry narrows the prediction intervals in 10 of the 14 model-placement configurations and improves calibration in 8 of them. The largest width reduction occurs for LLM (ZT)-integrated, whose width decreases by $2148.54$. However, interval compression does not guarantee better coverage, and the effect remains model-dependent. Structured and feature-based models show the clearest response, with consistent gains in MAE and $\MPIW$ alongside mixed calibration improvements. Sequence- and attention-based models are sensitive to uncertainty placement; the $\Dcov$ of TFT-integrated improves by $0.224$ and its QS by $439.25$, whereas BiLSTM-integrated deteriorates in both MAE and QS. Pretrained large models show the largest instability: symmetry shifts their interval width in both directions, and their calibration and QS do not improve in every case.

\begin{table}[!htbp]
\centering
\caption{Effect of removing the train-deployment asymmetry, computed as symmetric minus asymmetric. Negative values, shaded green, indicate improvement.}
\label{tab:delta_results}
\footnotesize
\setlength{\tabcolsep}{5pt}
\renewcommand{\arraystretch}{1.1}
\begin{tabular}{|p{1.9cm}|l|w{r}{1.55cm}|w{r}{1.55cm}|w{r}{1.55cm}|w{r}{1.75cm}|}
\hline
 &  & \multicolumn{1}{c|}{\textbf{Deterministic}} & \multicolumn{2}{c|}{\textbf{Interval}} & \multicolumn{1}{c|}{\textbf{Distributional}} \\
\cline{3-6}
\textbf{Model} & \textbf{Formulation} & \multicolumn{1}{c|}{$\Delta\MAE$} & \multicolumn{1}{c|}{$\Delta(\Dcov)$} & \multicolumn{1}{c|}{$\Delta\MPIW$} & \multicolumn{1}{c|}{$\Delta\QS$} \\
\hline
\multirow{2}{*}{SARIMAX} & Modular & \cellcolor{green!25}$-$737.21 & +0.490 & \cellcolor{green!25}$-$1072.90 & \cellcolor{green!25}$-$112.33 \\
& Integrated & \cellcolor{green!25}$-$737.21 & \cellcolor{green!25}$-$0.116 & \cellcolor{green!25}$-$55.22 & \cellcolor{green!25}$-$360.64 \\
\hline
\multirow{2}{*}{XGBoost} & Modular & \cellcolor{green!25}$-$29.47 & \cellcolor{green!25}$-$0.030 & +125.35 & +23.99 \\
& Integrated & \cellcolor{green!25}$-$257.43 & \cellcolor{green!25}$-$0.198 & \cellcolor{green!25}$-$34.12 & \cellcolor{green!25}$-$62.44 \\
\hline
\multirow{2}{*}{BiLSTM} & Modular & +468.93 & \cellcolor{green!25}$-$0.043 & +122.36 & \cellcolor{green!25}$-$7.94 \\
& Integrated & +515.31 & +0.003 & \cellcolor{green!25}$-$138.44 & +277.09 \\
\hline
\multirow{2}{*}{BiGRU-LSTM} & Modular & \cellcolor{green!25}$-$1000.92 & +0.497 & \cellcolor{green!25}$-$1149.53 & \cellcolor{green!25}$-$127.28 \\
& Integrated & \cellcolor{green!25}$-$1175.01 & \cellcolor{green!25}$-$0.568 & +209.13 & \cellcolor{green!25}$-$593.77 \\
\hline
\multirow{2}{*}{TFT} & Modular & \cellcolor{green!25}$-$972.36 & \cellcolor{green!25}$-$0.024 & \cellcolor{green!25}$-$767.34 & \cellcolor{green!25}$-$141.43 \\
& Integrated & \cellcolor{green!25}$-$924.75 & \cellcolor{green!25}$-$0.224 & \cellcolor{green!25}$-$63.52 & \cellcolor{green!25}$-$439.25 \\
\hline
\multirow{2}{*}{LLM (ZT)} & Modular & +1026.19 & +0.269 & \cellcolor{green!25}$-$557.85 & +526.03 \\
& Integrated & +1026.19 & +0.786 & \cellcolor{green!25}$-$2148.54 & +636.56 \\
\hline
\multirow{2}{*}{LLM (FT)} & Modular & +989.93 & \cellcolor{green!25}$-$0.120 & +350.76 & \cellcolor{green!25}$-$59.86 \\
& Integrated & +989.93 & +0.252 & \cellcolor{green!25}$-$556.14 & +572.04 \\
\hline
\end{tabular}
\end{table}

\begin{figure*}[!htbp]
    \centering
    \subfloat[XGBoost - Asymmetric\label{fig:xgb_asym}]{%
        \includegraphics[width=0.5\textwidth]{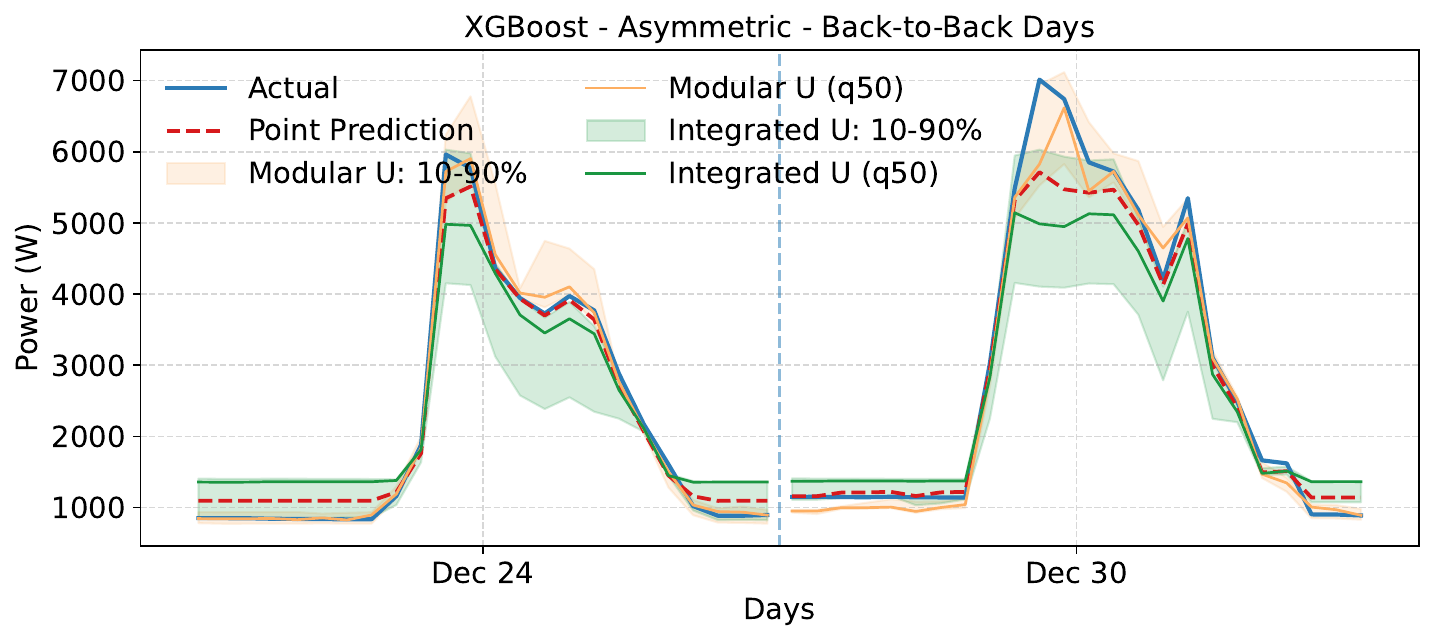}
    }
    \subfloat[XGBoost - Symmetric\label{fig:xgb_sym}]{%
        \includegraphics[width=0.5\textwidth]{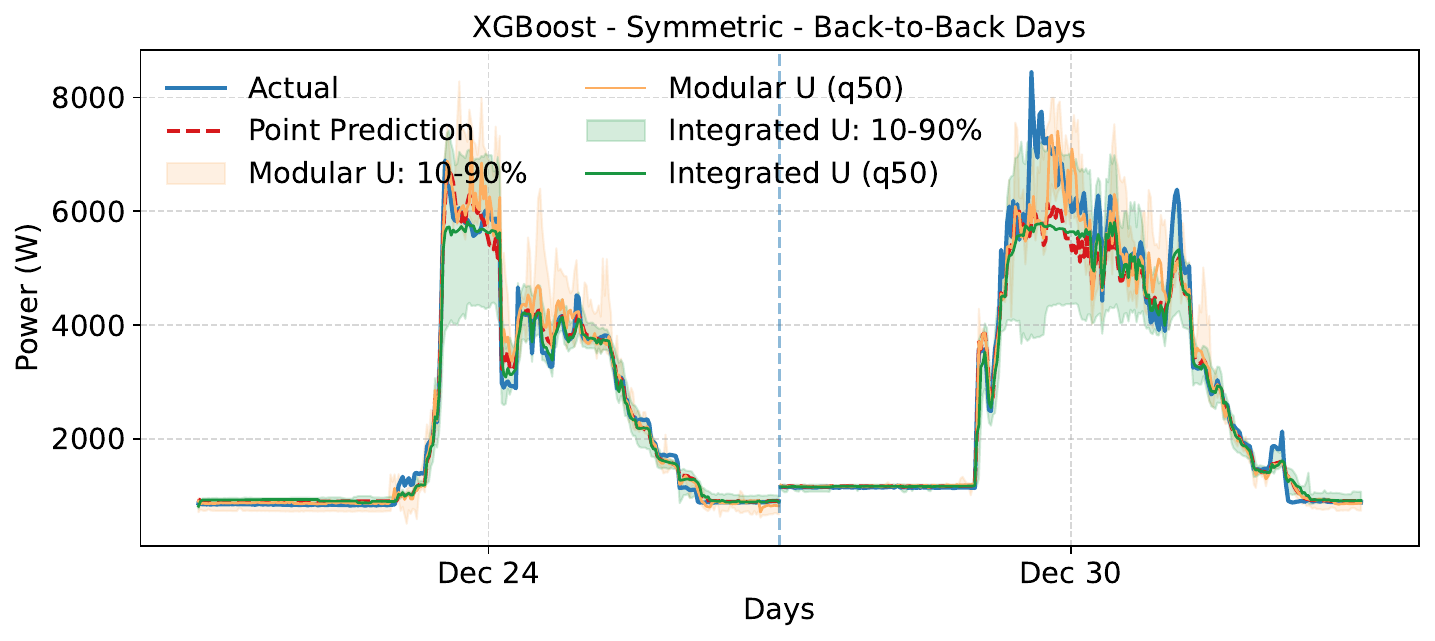}
    }

    \subfloat[BiGRU-LSTM - Asymmetric\label{fig:bigrulstm_asym}]{%
        \includegraphics[width=0.5\textwidth]{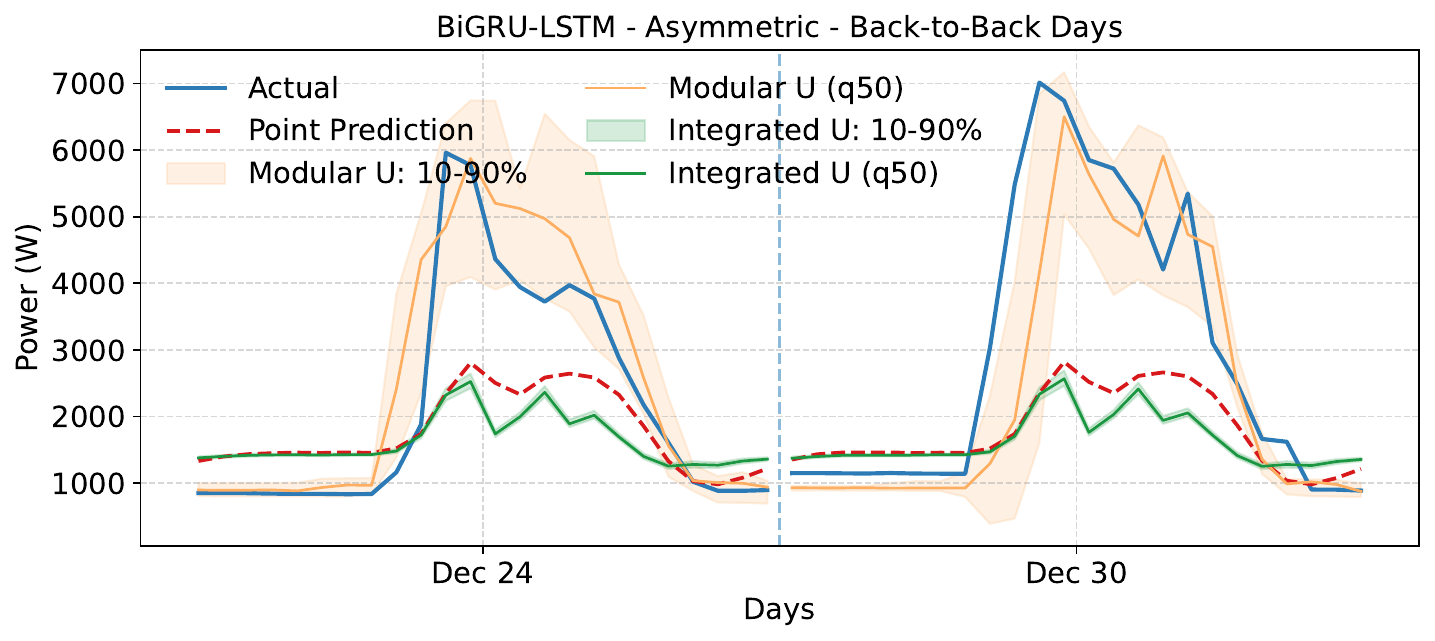}
    }
    \subfloat[BiGRU-LSTM - Symmetric\label{fig:bigrulstm_sym}]{%
        \includegraphics[width=0.5\textwidth]{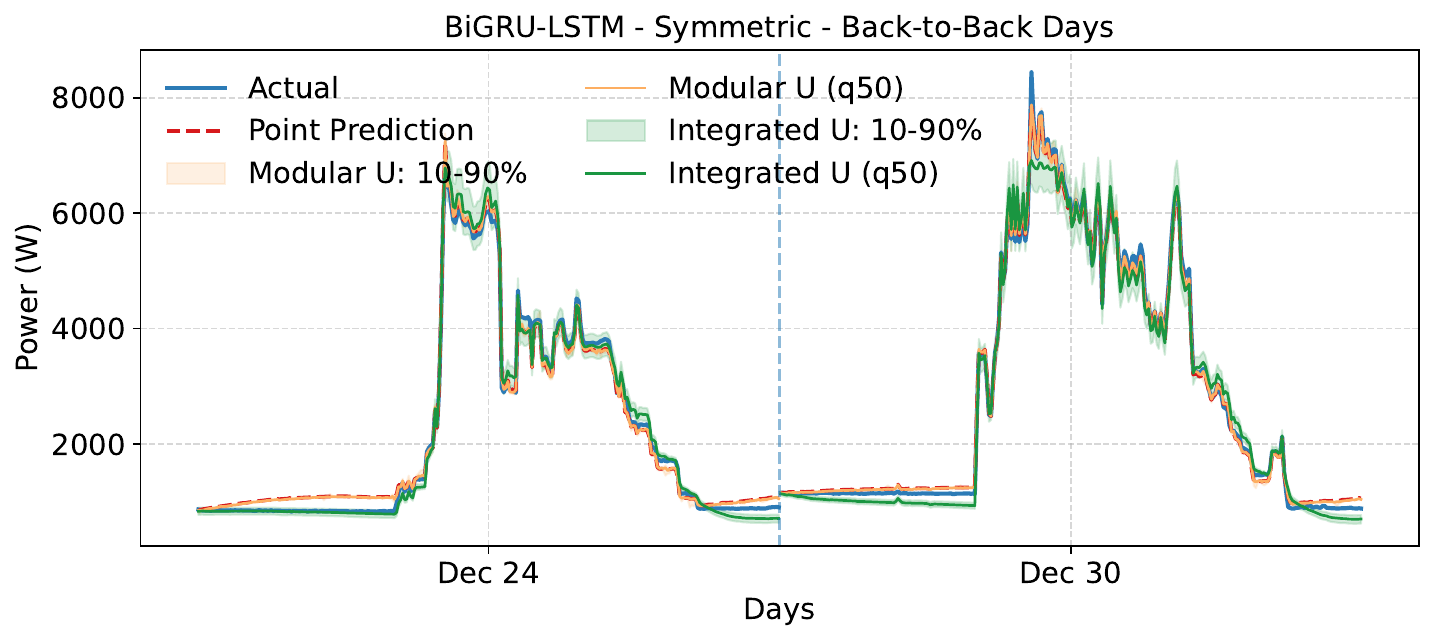}
    }

    \subfloat[LLM (FT) - Asymmetric\label{fig:llmft_asym}]{%
        \includegraphics[width=0.5\textwidth]{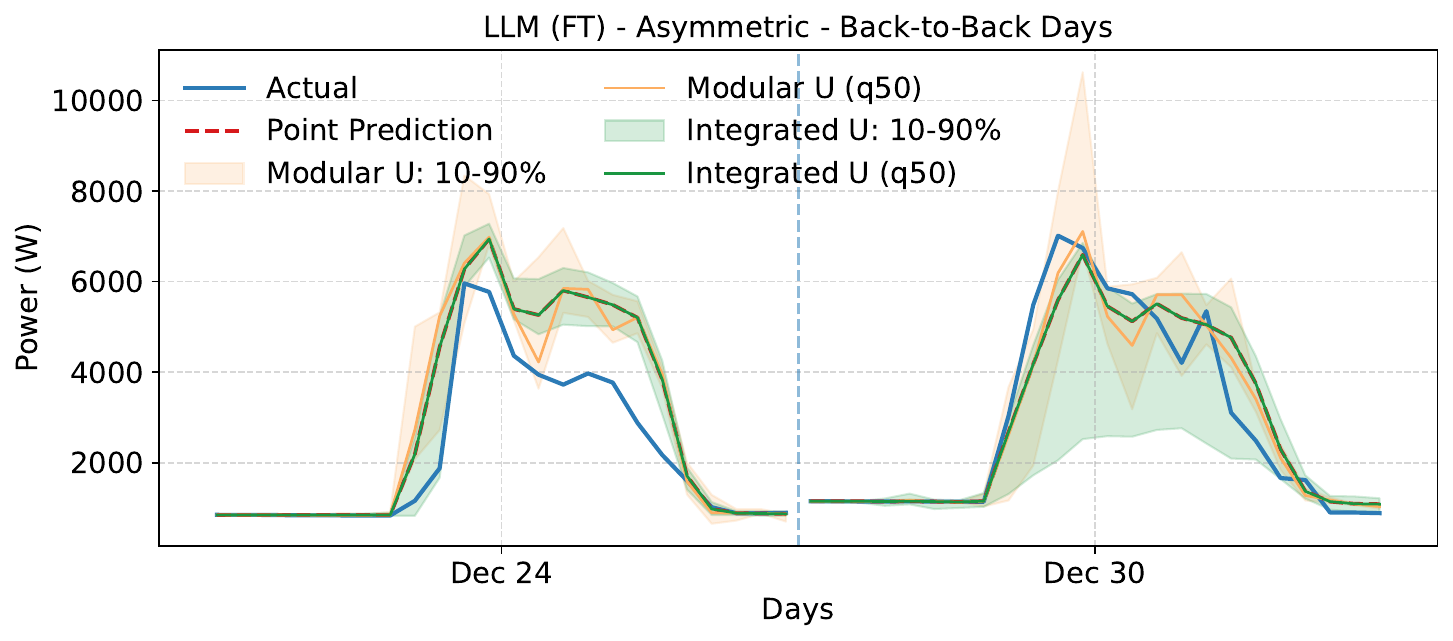}
    }
    \subfloat[LLM (FT) - Symmetric\label{fig:llmft_sym}]{%
        \includegraphics[width=0.5\textwidth]{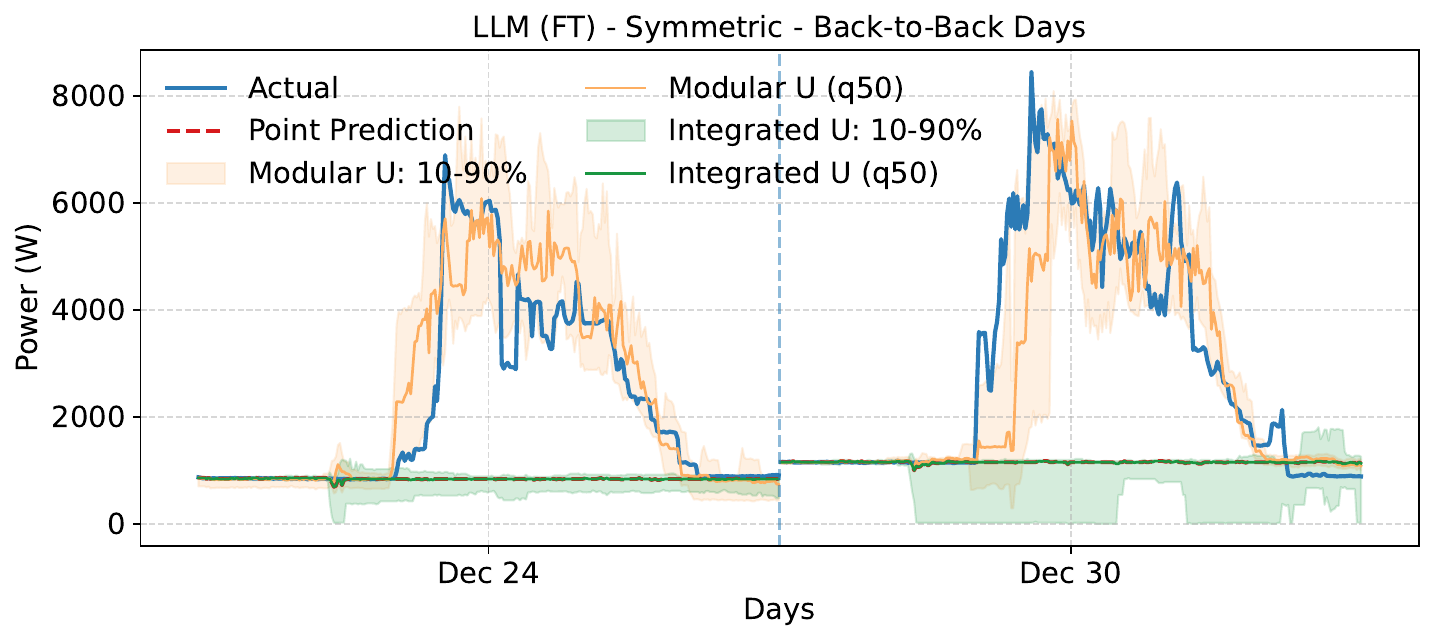}
    }
    \caption{Representative forecast waveforms under asymmetric and symmetric settings. XGBoost illustrates robust $\Fmod$ under mismatched inputs, BiGRU-LSTM shows sharp but under-calibrated integrated intervals, and LLM (FT) shows calibration improvement through interval expansion after adaptation. The paired plots show that removing train-deployment asymmetry changes the interval width but does not always improve alignment with the ground truth.}
    \label{fig:ablation_waveforms}
\end{figure*}

The persistent gap between $\Fmod$ and $\Fint$ under $X=X'$ provides direct evidence for $\mathcal{H}$~\ref{h5}, demonstrating that the difference is not just about input quality; it is intrinsic to how the two formulations handle uncertainty. Furthermore, the changes in Table~\ref{tab:delta_results} support $\mathcal{H}$~\ref{h2} as a model-dependent trend. Fig.~\ref{fig:ablation_waveforms} compares the forecast trajectories under the asymmetric and symmetric settings. The plots confirm that interval contraction under $X=X'$ does not always improve alignment with the ground truth, above all for sequence and pretrained models. For LLM (FT) at 5-minute resolution, the median forecast stays close to the base load throughout the day; only the modular band, which adds hour-of-day residual quantiles to the forecast, follows the daytime peak.

\Rtwo{\subsection{Dispersion of Errors and Interval Widths}\label{sec:dispersion}
The aggregate scores in Tables~\ref{tab:main_results} and~\ref{tab:delta_results} summarize each configuration by its mean. Fig.~\ref{fig:boxplots} shows the full distribution, over the two test days, of the absolute error $|P_{t+h}-\hat{P}^{(0.5)}_{t+h}|$ and of the interval width $\mathrm{Up}_{t+h}-\mathrm{Lo}_{t+h}$ for every model and placement under both protocols. Three patterns emerge. First, under asymmetry the integrated placement widens the error spread for the recurrent, attention-based, and statistical models: the interquartile range of the error is 1632\,W for BiGRU-LSTM-integrated against 687\,W for its modular counterpart, and the 95th percentile of the error reaches 3600 to 3980\,W for the integrated BiLSTM, BiGRU-LSTM, TFT, and SARIMAX, against 1740 to 2230\,W under the modular placement. Second, the integrated widths of these models change little from hour to hour, with median widths between 83 and 196\,W and an interquartile range of only 11\,W for SARIMAX, whereas the modular widths vary with the hour-of-day context, with interquartile ranges of 1400 to 1970\,W. A narrow, nearly constant band paired with a heavy error tail is the mechanism behind the under-coverage in Table~\ref{tab:main_results}. Third, the integrated widths of the pretrained forecasters vary most, with an interquartile range of 3906\,W for LLM (ZT); fine-tuning reduces it to 1587\,W. XGBoost-modular is the most stable configuration, with a median error of 102\,W, a 95th percentile of 358\,W, and a median width of 190\,W. Removing the asymmetry compresses the error distributions of SARIMAX, XGBoost, BiGRU-LSTM, and TFT; for TFT the 95th percentile of the error falls below 275\,W. The error tails of BiLSTM-integrated and both pretrained forecasters grow instead, with 95th percentiles above 5100\,W, in line with their positive $\Delta\MAE$ in Table~\ref{tab:delta_results}. Under symmetry, some integrated widths also collapse to almost zero, as seen for BiLSTM and LLM (ZT), which explains their near-zero coverage.

\begin{figure*}[!htbp]
    \centering
    \includegraphics[width=\linewidth]{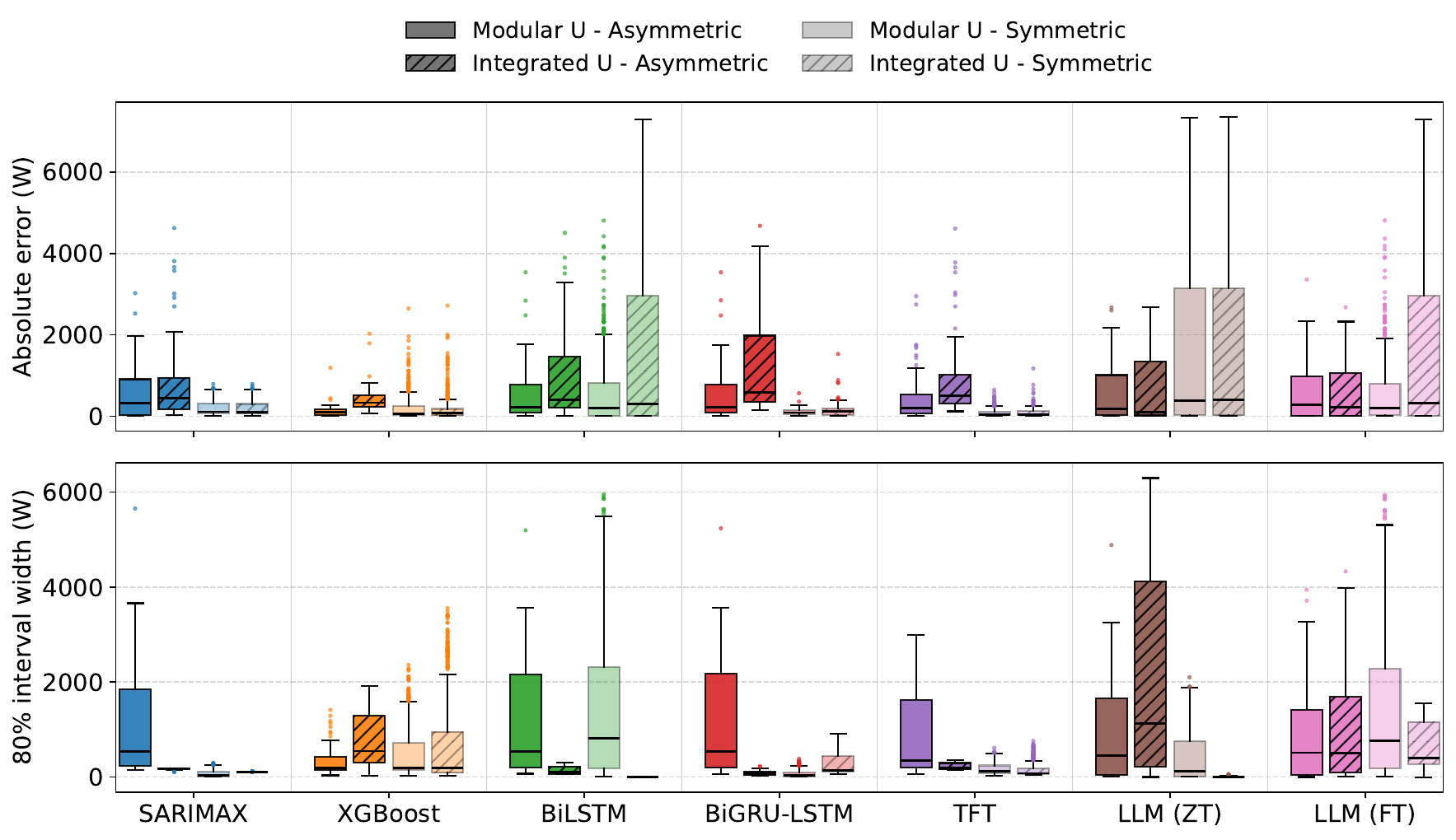}
    \caption{Distribution of the hourly absolute error (top) and the hourly interval width (bottom) over the two test days (48 hourly steps under the asymmetric protocol and 576 five-minute steps under the symmetric protocol), for each model and placement under the asymmetric and symmetric protocols. Boxes span the interquartile range, the line marks the median, and whiskers extend to 1.5 times the interquartile range.}
    \label{fig:boxplots}
\end{figure*}}

\subsection{Grid Scheduling and Reserve Planning: A Cost-Oriented Case Study}\label{cost}
The forecasting metrics reported so far are abstract evaluation quantities. Here, we map them to grid operation by expressing scheduling mismatch and reserve allocation as monetary terms under the downstream objective $J(F(D))$ in \eqref{eq:J}. For day-ahead scheduling over $H=24$, the accumulated mismatch is approximated as
\begin{equation}
E^{\mathrm{scheduled}}_{\mathrm{mismatch}} \approx \frac{24 \cdot \MAE}{1000} \quad [\mathrm{kWh/day}],
\end{equation}
with cost
\begin{equation}
\mathrm{Cost}^{\mathrm{scheduled}} = c_{\mathrm{energy}}\, E^{\mathrm{scheduled}}_{\mathrm{mismatch}}.
\end{equation}
For reserve planning, the 80\% prediction interval band in \eqref{band} is aggregated as
\begin{equation}
E^{\mathrm{reserve}}_{\mathrm{band}} = \frac{24 \cdot \MPIW}{1000} \quad [\mathrm{kWh/day}],
\end{equation}
with cost
\begin{equation}
\mathrm{Cost}^{\mathrm{reserve}} = c_{\mathrm{energy}}\, E^{\mathrm{reserve}}_{\mathrm{band}}.
\end{equation}
Using the commercial electricity tariff in Turkey, $c_{\mathrm{energy}}=0.12$~USD/kWh~\Rtwo{\citep{epdk2024}}, the total operational cost is
\begin{equation}
\mathrm{Cost}^{\mathrm{total}}=\mathrm{Cost}(J(F(D)))=\mathrm{Cost}^{\mathrm{scheduled}}+\mathrm{Cost}^{\mathrm{reserve}},
\end{equation}
expressing $J(F(D))$ in \eqref{eq:J} in monetary terms. Table~\ref{tab:operational_implications} shows that the preferable configurations are not always those with the lowest monetary cost. Instead, a useful operating point must balance calibration, scheduling mismatch, and reserve size at the same time. Under $X\!\rightarrow\!X'$, the $\Fmod$ of XGBoost, BiLSTM, BiGRU-LSTM, and TFT provide the most defensible tradeoffs. XGBoost-modular gives the best overall balance, with a low calibration error $(\Dcov=0.154)$ and the lowest total cost among the reliable configurations $(\mathrm{Cost}^{\mathrm{total}}=1.67$\,USD/day$)$. BiLSTM-modular and BiGRU-LSTM-modular are more expensive but preserve reliable coverage. TFT-modular also remains preferable to its integrated counterpart, because the latter reduces cost for the most part by collapsing the reserve band and losing coverage. The results further reveal three operational failure modes:
\begin{itemize}
\item Some models' $\Fint$ recover calibration by expanding the reserve band. For LLM (ZT), $\Dcov$ decreases from $0.425$ to $0.012$, but $E^{\mathrm{reserve}}_{\mathrm{band}}$ increases from $22.97$ to $51.73$\,kWh/day, raising $\mathrm{Cost}^{\mathrm{reserve}}$ from $2.76$ to $6.21$\,USD/day. Coverage is thus obtained through reserve inflation.

\item For structural and sequence-based $M$, $\Fint$ reduces reserve cost by narrowing the interval, which leads to severe under-coverage. In SARIMAX, $E^{\mathrm{reserve}}_{\mathrm{band}}$ drops from $27.37$ to $3.98$\,kWh/day, while $\Dcov$ increases from $0.258$ to $0.717$. The lower $\mathrm{Cost}^{\mathrm{total}}$ reflects an unsafe operating point rather than an improvement. The same pattern appears in BiLSTM, BiGRU-LSTM, and TFT.

\item For XGBoost, the integrated formulation worsens both reliability and cost. Compared with the modular case, $\mathrm{Cost}^{\mathrm{total}}$ increases from $1.67$ to $3.42$\,USD/day, while $\Dcov$ rises from $0.154$ to $0.342$. This degradation is driven by increases in both scheduling mismatch and reserve width.
\end{itemize}

These results show that uncertainty placement controls how forecast errors propagate into operation. A model can appear favorable in terms of MAE, interval width $\MPIW$, or coverage $\Dcov$ alone while still being unsafe or expensive to operate. Therefore, $\mathrm{Cost}^{\mathrm{total}}$ should be interpreted together with $\Dcov$ and $E^{\mathrm{reserve}}_{\mathrm{band}}$, rather than as an isolated cost metric.

\begin{table}[!htbp]
\centering
\caption{Cost-aware operational interpretation of uncertainty placement under train-deployment asymmetry. The italic line under each configuration gives its interpretation. Shaded configurations are preferable for operation, reflecting a better balance among calibration, scheduling cost, and reserve cost. The energy columns are $E^{\mathrm{scheduled}}_{\mathrm{mismatch}}$ and $E^{\mathrm{reserve}}_{\mathrm{band}}$; the cost columns are $\mathrm{Cost}^{\mathrm{scheduled}}$, $\mathrm{Cost}^{\mathrm{reserve}}$, and $\mathrm{Cost}^{\mathrm{total}}$.}
\label{tab:operational_implications}
\footnotesize
\setlength{\tabcolsep}{5pt}
\renewcommand{\arraystretch}{1.1}
\newcommand{\TfG}{\cellcolor{green!25}}
\newcommand{\TfGI}[1]{\multicolumn{7}{>{\columncolor{green!25}}l|}{\textit{#1}}}
\newcommand{\TfI}[1]{\multicolumn{7}{l|}{\textit{#1}}}
\begin{tabular}{|p{1.9cm}|l|w{r}{0.95cm}|w{r}{1.25cm}|w{r}{1.05cm}|w{r}{1.3cm}|w{r}{1.05cm}|w{r}{0.9cm}|}
\hline
 & & & \multicolumn{2}{c|}{\textbf{Energy (kWh/day)}} & \multicolumn{3}{c|}{\textbf{Cost (USD/day)}} \\
\cline{4-8}
\textbf{Model} & \textbf{Formulation} & \multicolumn{1}{c|}{$\Dcov$} & \multicolumn{1}{c|}{\makecell{Scheduling\\mismatch}} & \multicolumn{1}{c|}{\makecell{Reserve\\band}} & \multicolumn{1}{c|}{Scheduling} & \multicolumn{1}{c|}{Reserve} & \multicolumn{1}{c|}{Total} \\
\hline
\multirow{4}{*}{SARIMAX} & Modular & 0.258 & 22.18 & 27.37 & 2.66 & 3.28 & 5.94 \\\cline{2-8}
 & \TfI{Moderate calibration error with high reserve and scheduling cost} \\
\cline{2-8}
 & Integrated & 0.717 & 22.18 & 3.98 & 2.66 & 0.48 & 3.14 \\\cline{2-8}
 & \TfI{Lowest cost but unsafe due to severe under-coverage} \\
\hline
\multirow{4}{*}{XGBoost} & \TfG Modular & \TfG 0.154 & \TfG 5.11 & \TfG 8.85 & \TfG 0.61 & \TfG 1.06 & \TfG 1.67 \\\cline{2-8}
 & \TfGI{Best overall balance between cost, calibration, and efficiency} \\
\cline{2-8}
 & Integrated & 0.342 & 10.32 & 18.18 & 1.24 & 2.18 & 3.42 \\\cline{2-8}
 & \TfI{Higher cost with worse calibration} \\
\hline
\multirow{4}{*}{BiLSTM} & \TfG Modular & \TfG 0.133 & \TfG 26.15 & \TfG 29.23 & \TfG 3.14 & \TfG 3.51 & \TfG 6.65 \\\cline{2-8}
 & \TfGI{Reliable but expensive} \\
\cline{2-8}
 & Integrated & 0.779 & 25.04 & 3.32 & 3.00 & 0.40 & 3.40 \\\cline{2-8}
 & \TfI{Lower cost but unsafe due to poor coverage} \\
\hline
\multirow{4}{*}{BiGRU-LSTM} & \TfG Modular & \TfG 0.133 & \TfG 26.66 & \TfG 29.24 & \TfG 3.20 & \TfG 3.51 & \TfG 6.71 \\\cline{2-8}
 & \TfGI{Reliable but high reserve cost} \\
\cline{2-8}
 & Integrated & 0.800 & 31.23 & 2.10 & 3.75 & 0.25 & 4.00 \\\cline{2-8}
 & \TfI{Lower reserve cost but worst reliability} \\
\hline
\multirow{4}{*}{TFT} & \TfG Modular & \TfG 0.238 & \TfG 25.08 & \TfG 22.50 & \TfG 3.01 & \TfG 2.70 & \TfG 5.71 \\\cline{2-8}
 & \TfGI{Moderate calibration with high cost} \\
\cline{2-8}
 & Integrated & 0.779 & 24.12 & 5.39 & 2.89 & 0.65 & 3.54 \\\cline{2-8}
 & \TfI{Lower cost but insufficient coverage} \\
\hline
\multirow{4}{*}{LLM (ZT)} & Modular & 0.425 & 14.30 & 22.97 & 1.72 & 2.76 & 4.48 \\\cline{2-8}
 & \TfI{Lower cost but weak calibration} \\
\cline{2-8}
 & Integrated & 0.012 & 14.30 & 51.73 & 1.72 & 6.21 & 7.93 \\\cline{2-8}
 & \TfI{Best calibration but achieved via excessive reserve cost} \\
\hline
\multirow{4}{*}{LLM (FT)} & Modular & 0.300 & 13.77 & 23.35 & 1.65 & 2.80 & 4.45 \\\cline{2-8}
 & \TfI{Better scheduling but weak calibration} \\
\cline{2-8}
 & Integrated & 0.154 & 13.77 & 27.10 & 1.65 & 3.25 & 4.90 \\\cline{2-8}
 & \TfI{Improved calibration with higher reserve cost} \\
\hline
\end{tabular}
\end{table}

\section{Conclusion and Future Extensions}\label{conc}
This paper investigated probabilistic load forecasting under train-deployment asymmetry by treating uncertainty placement as an explicit design variable. Using a unified framework $F(D)$ that separates preprocessing, prediction, and uncertainty estimation, we compared modular post-hoc uncertainty and integrated in-model uncertainty across structured statistical, feature-based, sequence, attention-based, and pretrained forecasting families under both asymmetric and symmetric deployment settings. The results show that the value of uncertainty placement depends on the model rather than being universal. Under train-deployment asymmetry, the modular formulation was more reliable for most model families, whereas the integrated formulation often produced either sharper intervals with severe under-coverage or better coverage only through interval expansion. For example, in TFT, the integrated formulation reduced $\MPIW$ from 937.43 to 224.50, a 76.1\% reduction, but increased $\Dcov$ from 0.238 to 0.779, indicating that the sharper interval came at the expense of reliability. In LLM (FT), integrated uncertainty improved $\Dcov$ from 0.300 to 0.154, a 48.6\% reduction, but increased $\MPIW$ from 972.74 to 1129.17, corresponding to a 16.1\% interval expansion. The symmetric setting further showed that removing the mismatch changes the magnitude of these effects but does not eliminate them, since uncertainty placement remained architecture-dependent even when $X=X'$. The operational case study led to the same conclusion. Under asymmetry, integrated LLM (ZT) improved $\Dcov$ from 0.425 to 0.012 but increased the reserve-band cost from 2.76 to 6.21\,USD/day, while integrated SARIMAX reduced the total cost from 5.94 to 3.14\,USD/day only by accepting severe under-coverage, with $\Dcov$ worsening from 0.258 to 0.717. Likewise, XGBoost-modular achieved the strongest safe balance, with $\Dcov=0.154$, $\mathrm{Cost}^{\mathrm{scheduled}}=0.61$\,USD/day, $\mathrm{Cost}^{\mathrm{reserve}}=1.06$\,USD/day, and $\mathrm{Cost}^{\mathrm{total}}=1.67$\,USD/day, whereas its integrated counterpart raised the total cost to 3.42\,USD/day and also worsened calibration. These results show that the lowest-cost formulation is not always the safest, and the best-calibrated formulation is not always the most efficient. Uncertainty placement should be treated as a system-level design choice that governs the tradeoff among calibration, sharpness, reserve efficiency, and operating cost under realistic deployment conditions.

\Rone{The study has several limitations. It uses a single commercial building from one competition dataset, and its test period covers two days, or 48 hourly steps, so the results characterize this deployment rather than establish general rules across buildings and seasons. The asymmetric protocol applies one fixed degradation pattern, defined by the competition, rather than a range of missingness levels. Intervals are evaluated at a single nominal level of 80\%. The cost analysis uses a flat energy tariff and approximates the daily scheduling and reserve energies from the MAE and the mean interval width, which omits time-varying prices and asymmetric imbalance penalties. The uncertainty operator is also fixed after training rather than updated during deployment.}

\Rone{Future work will address these limitations along three lines. First, the analysis will be extended to multiple buildings, longer test periods, and graded degradation levels. Second, the placement comparison will be combined with transfer-learning and domain-adaptation methods, to test whether adapting the predictive model changes the preferred placement. Third, we will develop adaptive and cost-aware uncertainty mechanisms that adjust to the degree of deployment mismatch and to the forecasting architecture, instead of relying on a single fixed formulation.}

\Rtwo{\section*{Data and Code Availability}
The dataset is available under a CC BY 4.0 license \citep{gomes_2024_14275645}. The code for preprocessing, model training, both uncertainty placements, evaluation, and the cost mapping is available at \url{https://github.com/sarahalshareeda/uncertainty-placement}, archived at \href{https://doi.org/10.5281/zenodo.23005836}{doi:10.5281/zenodo.23005836}.}

\bibliographystyle{elsarticle-harv}
\bibliography{references}
\end{document}